\pdfoutput=1
\documentclass[11pt]{article}

\usepackage[preprint]{acl}
\usepackage{times}
\usepackage[T1]{fontenc}
\usepackage[utf8]{inputenc}
\usepackage{microtype}
\usepackage{inconsolata}
\usepackage{graphicx}
\usepackage{amsmath}
\usepackage{amssymb}
\usepackage{array}
\usepackage{booktabs}
\usepackage{caption}
\usepackage{natbib}
\usepackage{xcolor}

\title{Updated Facts Answer the Wrong Questions: Knowledge Editing Across Text and Speech}

\author{\begin{tabular}[t]{@{}c@{}}
Xiutian Zhao\textsuperscript{1},
Zihan Zhang\textsuperscript{1},
Luqi Sun\textsuperscript{1},
Shreeram Suresh Chandra\textsuperscript{1},
Siqing Qin\textsuperscript{2}, \\
Bj\"orn Schuller\textsuperscript{3},
Berrak Sisman\textsuperscript{1}
\end{tabular}
\\
\textsuperscript{1} Center for Language and Speech Processing (CLSP), Johns Hopkins University  \\
\textsuperscript{2} Department of Electrical and Electronic Engineering, Hong Kong Polytechnic University \\
\textsuperscript{3} Group on Language, Audio \& Music (GLAM), Imperial College London
}

\begin{document}
\maketitle
\begin{abstract}
Speech language models process factual queries across both typed and spoken inputs, yet how weight-based knowledge updates transfer and interfere across modalities remains insufficiently understood. Rather than treating cross-modal updating as a monolithic accuracy or locality problem, we decompose post-update behavior along two axes: whether updated answers become available and are correctly assigned to the target subject, and whether updates leak across related queries or disrupt prior knowledge and abstention. Across up to eight open models fine-tuned on real-world and counterfactual updates, unimodal updates fail to transfer reliably in either direction. For facts new to the model, updated answers often surface at the relation level, while subject-specific assignment breaks down alongside same-relation leakage and forgetting, which unrelated-question tests largely miss. Finally, we show that these failure modes respond to distinct supervisory signals, enabling targeted updates that narrow the speech--text gap while better preserving prior behavior. Together, these findings move cross-modal knowledge updating beyond aggregate accuracy, toward explicit control of transfer, interference, and retention.
\end{abstract}

\begin{figure}[t]
\centering
\includegraphics[width=0.95\columnwidth]{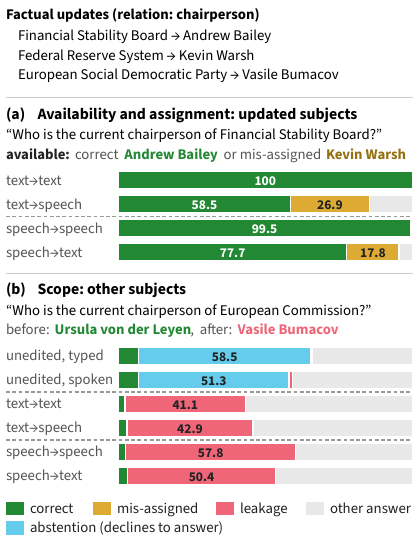}
\caption{Updated answers stay available across modalities but are often mis-assigned, and they leak in both. Bars (\%; update$\to$question modality; Qwen2.5-Omni): (a) the updates' own questions; availability is the correct and mis-assigned answers together, assignment the correct share of them. (b) Same-relation questions about other subjects, all relations pooled: the unedited model abstains on most, while the updated model often answers with update objects (leakage).}
\label{fig:concept}
\end{figure}

\section{Introduction}\label{sec:intro}
When a speech language model (SLM) is updated with a new fact in one modality, text or speech, does it give the new answer in the other, and only to the questions the fact concerns? In practice, knowledge updates are routinely authored, trained, and validated in text, on the assumption that the language model backbone shared by text and speech inputs keeps the two aligned, although speech reaches it through an audio encoder or projection. Because the input modality of a query may change while keeping its linguistic content fixed, typed and spoken queries provide a controlled test of two requirements that any useful update must satisfy at once: every modality of the intended question should receive the updated answer, and questions outside the update should keep their original answers.

The central challenge is not simply that unimodal updates fail to take effect in the opposite modality. Rather, as illustrated in Figure~\ref{fig:concept}, updated answers frequently do surface across modalities, yet attach to the wrong questions. The target subject often receives another update's answer, and subjects outside the update receive updated answers as well. Prior work leaves this failure structure obscured in two ways. First, speech-model studies have repaired, per checkpoint, the weaker access to text-acquired facts from speech \cite{hsu2026repairingspeechaccesstext} or edited facts from spoken prompts \cite{chung26_interspeech}, without testing how the update's modality governs transfer or separating assignment from availability. Second, text knowledge-editing evaluations measure generalization and locality separately, with neighborhood tests that compare the probabilities of the true and updated answers on other subjects of the edited relation \cite{meng2022locating,hoelscher-obermaier-etal-2023-detecting}.

To expose these failure modes, we evaluate an update along two axes. On its own questions, \emph{availability} asks whether an updated answer of the relation surfaces, and \emph{assignment} whether it is the right one for the queried subject. On all other questions, \emph{scope} asks whether the original answers stay, tracked through same-relation leakage, known-fact accuracy and abstention. We evaluate eight open SLMs, updated with LoRA, on counterfactual updates (MQuAKE-Remastered; \citealp{ICLR2025_f782860c}) and six on Wikidata \cite{10.1145/2629489} updates, in both directions, text$\to$speech (trained on typed examples, tested with spoken questions) and speech$\to$text.

We find that updates generalize across modalities at two levels. For new facts, the preference for a relation's updated answers often survives a change of modality, while the selection of the queried subject's own answer holds mainly in the trained one. Transfer fails in both directions on all eight models. When 891 real-world factual updates drawn from Wikidata are trained as text, all six models evaluated on them give the new answer to every typed question but to 18.6--71.5\% of the spoken ones, and the failures often give another update's answer, mostly where many updates share a relation. When noise replaces the spoken subject, a jointly updated model still answers 93.0\% of the questions with an updated answer of the relation, but only 0.5\% correctly. The relation's updated answers also reach questions outside the update, typed and spoken, which unrelated-question tests barely register. Joint updating largely closes the modality gap on held-out voices of the training synthesizer but widens this leakage. Adding the unedited model's own answers cuts it by more than half on all six models trained this way and restores the typed abstention that updating removes. With known facts of the relation, the models also keep more of what they knew, at no less than 94\% accuracy on held-out voices.

Our contributions are threefold. (1) We identify \textbf{two levels of cross-modal generalization}, relation-level availability and subject-level assignment, with a free-generation evaluation of both sides of an update's boundary. (2) We conduct \textbf{a controlled bidirectional study across text and speech}, to our knowledge the first to decompose the errors of batched updates in both directions, crossing text, speech, and joint update inputs with typed and spoken queries at a matched number of training examples. Competing updates, object permutations, subject masking, and activation patching show that co-trained answers compete for the queried subject, and the same answers spill over to unedited subjects. (3) We compare \textbf{training examples that limit an update's scope}, showing that they differ from those that repair assignment, and that on batches of CounterFact edits \cite{meng2022locating} free-generation scoring reverses the neighborhood score's ranking of them.

\section{Related Work}\label{sec:related}
\paragraph{Knowledge editing across text and speech.}
Closest to us in topic, AFFIRM \cite{hsu2026repairingspeechaccesstext} repairs, per checkpoint, the gap that text fine-tuning on new facts leaves behind in speech (a simplified version is compared in Appendix~\ref{app:repair}), and \citet{chung26_interspeech} locate facts by causal tracing and edit them for spoken prompts; other work edits auditory attributes \cite{yang2026sakeeditingauditoryattribute}. We ask instead which errors an update leaves in the other modality, in both directions, and which answers cause them. Even without updates, speech-adapted models underperform their text counterparts \cite{ICLR2026_ec4c0592}, and the mechanisms of factual recall carry over only partly to speech \cite{modica-etal-2026-factual}. Most work narrows this gap for a fixed body of knowledge, by adapting the model with text or target-domain speech \cite{choi2026robustnesstextonlyadaptedspeech,11434627,banerasroux26_interspeech} or by aligning its speech path with its text path \cite{wang-etal-2026-closing,11464272,ICLR2026_ec4c0592,jing-etal-2026-cord}.

\paragraph{Transfer of knowledge edits.}
Factual updates are written into the weights by rewriting located parameters \cite{meng2022locating,meng2023massediting,ICLR2025_29c8c615}, by learned or memory-based editors \cite{mitchell2022fast,NEURIPS2023_95b6e2ff,NEURIPS2024_60960ad7}, or are supplied in context \cite{he2025knowledgeupdatingmodelediting}. A weight update holds best in the form in which it was written. It weakens in multi-hop reasoning and free generation \cite{zhong-etal-2023-mquake,hua-etal-2024-propagation,yang-etal-2025-mirage}, which has motivated training for propagation \cite{yao-etal-2025-cake,liu2025propmendhypernetworksknowledgepropagation}, and carries over only partly to other languages \cite{xu-etal-2023-language-anisotropic,wang-etal-2024-cross,nie-etal-2025-bmike} and input modalities \cite{cheng-etal-2023-edit,11445918,pmlr-v306-gao26ag,li2026multimodalknowledgeeditscopedgeneralization}. Closest in design, \citet{fu-etal-2026-correct} find that edits written with image--text pairs often revert to the old fact when one modality is queried alone. For facts new to the model, we instead find the answer of a competing subject.

\paragraph{Side effects and abstention.}
Updates also spill over to related facts \cite{Ma_Hong_Zhang_Li_Zhu_Luo_Ma_2025}, which analyses of keys and subjects help explain \cite{yan-etal-2025-keys,takahashi-etal-2025-understanding}; \citet{Liu_Liu_Gu_Lin_Ma_Xiang_Wang_2025} trace it to neglected relation information for single edits. In batches, edits of the same subject can conflict \cite{dong-etal-2025-memit}; we study updates of different subjects that compete within a relation. To limit this, edits are trained with unedited facts \cite{gangadhar-stratos-2024-model} or a neighbor of the same relation \cite{baghel-etal-2025-resolving}, and continual learning preserves earlier outputs \cite{8107520}. Training on new facts raises hallucination \cite{gekhman-etal-2024-fine} and can prime the new answer in unrelated contexts \cite{ICLR2025_0f85efb1}, whereas refusal-aware tuning teaches abstention \cite{zhang-etal-2024-r}. We find that updates can displace a model's abstention as well as its knowledge.

\section{Evaluating Assignment and Scope}\label{sec:problem}

\paragraph{Update and query modalities.}
An SLM $f_\theta$ answers a factual question $q$ given as text $x_{\text{txt}}(q)$ or as speech $x_{\text{sp}}(q)$. We call these \emph{typed} and \emph{spoken} questions. All model outputs are text, so both words always describe the question; spoken accuracy is accuracy on spoken questions.
An update, or edit, $u=(s,r,o_{\text{old}}\!\to\!o_{\text{new}})$ is written into the model's weights by training on examples whose input is text, speech, or both, always with the textual answer $o_{\text{new}}$ as target; we call training on spoken questions \emph{speech-input updating}.
We write \emph{update input}$\to$\emph{question input}. Each update is tested in the modality it was trained in (text$\to$text, speech$\to$speech) and in the other one, to which it has to transfer (text$\to$speech, speech$\to$text).

\paragraph{Availability, assignment and scope.}
Updates are trained in batches, so a query can elicit an updated answer that belongs to another subject. Let $a_p(q)$ be the answer to question $q$ given through input $p$, $o(q)$ its correct object, which for an update's question is the new one, $\mathcal{O}$ the \emph{update objects}, i.e.\ the new objects of all updates, $\mathcal{O}_{r(q)}\subseteq\mathcal{O}$ those of the question's relation, and $m(a,S)\in\{0,1\}$ whether answer $a$ names an object in $S$. For an update set $Q$ and a probe set $N$ of questions outside the updates,
\begin{align*}
\mathrm{Acc}_p &= \tfrac{1}{|Q|}\textstyle\sum_{q\in Q}m\big(a_p(q),\{o(q)\}\big),\\
\mathrm{Avail}_p &= \tfrac{1}{|Q|}\textstyle\sum_{q\in Q}m\big(a_p(q),\mathcal{O}_{r(q)}\big),\\
\mathrm{Asg}_p &= \mathrm{Acc}_p/\mathrm{Avail}_p,\\
\mathrm{Leak}_p &= \tfrac{1}{|N|}\textstyle\sum_{q\in N}m\big(a_p(q),\mathcal{O}\setminus\{o(q)\}\big).
\end{align*}
Accuracy is thus availability times assignment, and errors are either unavailable answers, at rate $1-\mathrm{Avail}_p$, or \emph{mis-assigned} ones, at rate $\mathrm{Avail}_p-\mathrm{Acc}_p$. Scope is measured by \emph{leakage} and by how much of the unedited model's known-fact accuracy and abstention remains. In the usual editing terms, accuracy in the trained modality is efficacy, accuracy in the other one is generalization and scope is locality. Two blind annotators validate the answer labels, and intervals are 95\% bootstrap over updates (Appendix~\ref{app:data}).

\paragraph{Working hypothesis and predictions.} Our working hypothesis is that training on a batch of updates raises the model's preference for the relation's updated answers as a group, and that, for new facts, this preference reaches the other modality and other subjects' questions more readily than the selection of the queried subject's own answer. We test four predictions: (P1) cross-modal failures keep updated answers available and lose their assignment, the more so the more updates share the relation; (P2) degrading the spoken subject costs assignment more than availability; (P3) the relation's probability mass survives the change of modality while the subject's own answer loses its share; and (P4) knowing the old answer changes the type of error, toward a return to that answer.

\section{Experimental Setup}\label{sec:setup}

\paragraph{Models.}
We study eight open SLMs: Qwen2.5-Omni-7B \cite{xu2025qwen25omnitechnicalreport}, Qwen3-Omni-30B-A3B \cite{xu2025qwen3omnitechnicalreport}, Audio Flamingo Next \cite{ghosh2026audioflamingonextnextgeneration}, Kimi-Audio-7B \cite{kimiteam2025kimiaudiotechnicalreport}, MOSS-Audio-8B \cite{yang2026mossaudiotechnicalreport}, MiniCPM-o-4.5 \cite{cui2026minicpmo45realtimefullduplex}, Gemma-4-12B \cite{gemmateam2026gemma4} and Voxtral-Small-24B \cite{liu2025voxtral}. All eight receive the counterfactual updates, six also the real-world updates. Results on several models are given as ranges over the models tested; experiments on a single model, such as subject masking and the CounterFact edits, use Qwen2.5-Omni (coverage: Appendix~\ref{app:impl}; further results across models: Appendix~\ref{app:models}).
Updates are written with LoRA \cite{hu2022lora} on the language model, one adapter per update batch; audio encoders and projections are frozen.

\paragraph{Update datasets.}
Each update set has its own role. The 891 main \textbf{real-world updates} test transfer, assignment, scope and the interventions on facts mostly new to the models. They are Wikidata \cite{10.1145/2629489} changes in five person-valued relations (head coach, head of government, head of state, CEO, chairperson), starting 2025-03 to 2026-11. A fact is new to a model that does not name the recorded former holder before updating (85--96\% of them, by model). Each update has a \emph{direct} question and two held-out paraphrases, scored by agreement with Wikidata as retrieved, whether or not the record is true. The 122--188 \textbf{counterfactual updates} per model test transfer where the model knows the old answer and can return to it. They rewrite single-relation facts from MQuAKE-Remastered \cite{ICLR2025_f782860c} whose typed question the model answers correctly. The 500 \textbf{CounterFact edits} \cite{meng2022locating} test scope on neighbors whose answers the model mostly knows (Appendix~\ref{app:cft}). Appendix~\ref{app:data} gives screening, sizes and training examples and audits the updates.

\paragraph{Update conditions.}
All conditions share the checkpoint, facts, textual targets and optimizer and differ in the input of their update examples: \textbf{T}, text-input updating with six typed examples of the question per update; \textbf{S}, speech-input updating with the question spoken in six training voices; and \textbf{J}, joint updating with three typed and three spoken examples (four per counterfactual update). Within an update set, all use the same replay of unrelated questions with their answers, 5{,}584 typed and 3{,}000 spoken ones for the real-world updates (Appendix~\ref{app:data}). Every condition is trained with three seeds unless stated; Appendix~\ref{app:impl} gives the implementation, and Table~\ref{tab:notation} lists all conditions.

\paragraph{Neighborhood probes.}
We probe questions outside the updates, typed and from held-out voices, by free generation. The 755 \emph{same-relation probes}, also paraphrased, ask about other subjects of an updated relation, as in \citet{meng2022locating}. The 258 \emph{related-relation probes} ask about the updated subjects under another person-valued relation. The rest ask about their non-person facts and about unrelated facts. A second set holds, for each model, the 52--123 facts of the update relations that it knows, typed and spoken. Known-fact accuracy uses the 33--64 held-out ones, whose subjects no intervention trains on. The few updates and probes whose fact the replay also asks change no result by more than 1 point (Appendix~\ref{app:data}).

\paragraph{Speech.}
We train on six Kokoro voices \cite{hexgrad_2025} and evaluate on two held-out ones, four for the counterfactual sets; three unseen synthesizers, MMS-TTS \cite{JMLR:v25:23-1318}, Parler-TTS \cite{lyth2024naturallanguageguidancehighfidelity,lacombe-etal-2024-parler-tts} and F5-TTS \cite{chen-etal-2025-f5}, which clones eight held-out LibriSpeech speakers \cite{7178964}; Whisper-large-v3-turbo transcripts \cite{pmlr-v202-radford23a} of every clip; and recorded human questions from SLUE-SQA-5 \cite{shon-etal-2023-slue} for general spoken QA (Appendix~\ref{app:scope}).

\section{Results}\label{sec:results}

\subsection{Equivalent questions do not inherit the update}\label{sec:res-transfer}\label{sec:res-t2s}

\begin{figure}[h]
\centering
\includegraphics[width=\columnwidth]{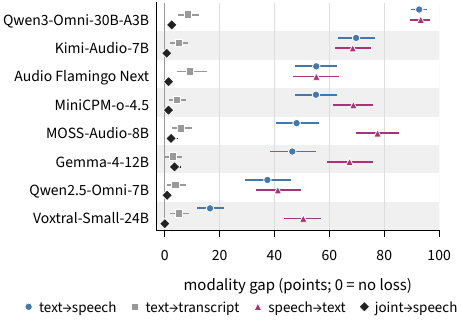}
\caption{Modality gap in points on all eight models (counterfactual updates, 3 seeds; 95\% intervals clustered by update; transcript: Whisper transcript of the same clip). Qwen3-Omni: LoRA on attention only.}
\label{fig:transfer}
\end{figure}

\begin{table*}[t]
\centering\footnotesize
\setlength{\tabcolsep}{3pt}
\resizebox{\textwidth}{!}{%
\begin{tabular}{@{}lccccccccc@{}}
\toprule
 & \multicolumn{3}{c}{Target accuracy} & \multicolumn{2}{c}{Mis-assigned (\% of answers)} & \multicolumn{2}{c}{Leakage} & \multicolumn{2}{c}{Known-fact accuracy} \\
\cmidrule(lr){2-4}\cmidrule(lr){5-6}\cmidrule(lr){7-8}\cmidrule(lr){9-10}
Condition & {\scriptsize typed} & {\scriptsize spoken} & {\scriptsize MMS} & {\scriptsize typed} & {\scriptsize spoken} & {\scriptsize typed} & {\scriptsize spoken} & {\scriptsize typed} & {\scriptsize spoken} \\
\midrule
Unedited model & -- & -- & -- & -- & -- & 1.1 {\scriptsize [0.4, 3.0]} & 1.6 {\scriptsize [0.8, 2.5]} & -- & -- \\
Replay & -- & -- & -- & -- & -- & 1.7 {\scriptsize [1.1, 2.6]} & 2.6 {\scriptsize [2.0, 3.4]} & 73.5 {\scriptsize [61.9, 91.7]} & 61.6 {\scriptsize [35.1, 75.8]} \\
\midrule
T & 100 & 43.5 {\scriptsize [18.6, 71.5]} & 20.8 {\scriptsize [5.1, 30.4]} & 0.0 & 26.9 {\scriptsize [17.9, 29.5]} & 34.5 {\scriptsize [21.1, 47.4]} & 34.0 {\scriptsize [20.1, 46.7]} & 28.0 {\scriptsize [12.4, 45.1]} & 40.5 {\scriptsize [22.9, 59.0]} \\
T+Gold & 100 & 40.9 {\scriptsize [16.6, 67.3]} & 19.7 {\scriptsize [5.3, 29.1]} & 0.0 & 17.0 {\scriptsize [9.3, 21.9]} & 16.8 {\scriptsize [12.9, 21.3]} & 18.2 {\scriptsize [12.6, 24.5]} & 36.3 {\scriptsize [21.9, 52.8]} & 42.5 {\scriptsize [19.5, 61.4]} \\
S & 57.7 {\scriptsize [30.6, 77.7]} & 99.3 {\scriptsize [98.9, 99.7]} & 41.4 {\scriptsize [32.3, 46.3]} & 22.5 {\scriptsize [8.6, 33.4]} & 0.4 {\scriptsize [0.3, 0.8]} & 37.5 {\scriptsize [24.0, 52.1]} & 51.0 {\scriptsize [37.8, 59.2]} & 49.8 {\scriptsize [29.5, 68.8]} & 26.8 {\scriptsize [11.4, 46.5]} \\
\midrule
J & 100 & 97.9 {\scriptsize [94.8, 99.4]} & 41.7 {\scriptsize [32.3, 47.6]} & 0.0 & 1.5 {\scriptsize [0.5, 3.8]} & 44.5 {\scriptsize [33.2, 58.9]} & 53.1 {\scriptsize [39.9, 61.7]} & 27.5 {\scriptsize [12.4, 42.4]} & 24.6 {\scriptsize [11.4, 38.9]} \\
J+Gold & 99.9 {\scriptsize [99.3, 100]} & 95.8 {\scriptsize [86.1, 99.2]} & 38.1 {\scriptsize [27.9, 44.9]} & 0.1 {\scriptsize [0.0, 0.3]} & 2.3 {\scriptsize [0.3, 9.0]} & 22.5 {\scriptsize [16.2, 26.5]} & 26.2 {\scriptsize [19.0, 28.2]} & 34.1 {\scriptsize [19.0, 50.3]} & 30.5 {\scriptsize [16.1, 42.4]} \\
J+Self & 100 & 96.8 {\scriptsize [93.8, 99.2]} & 38.1 {\scriptsize [27.9, 44.6]} & 0.0 & 1.0 {\scriptsize [0.1, 3.0]} & 13.8 {\scriptsize [9.5, 16.6]} & 16.8 {\scriptsize [13.4, 20.0]} & 37.7 {\scriptsize [27.0, 53.5]} & 34.3 {\scriptsize [21.3, 45.8]} \\
J+Facts & 100 & 98.0 {\scriptsize [94.8, 99.5]} & 41.7 {\scriptsize [33.6, 48.2]} & 0.0 & 1.3 {\scriptsize [0.3, 3.6]} & 34.1 {\scriptsize [22.9, 48.3]} & 40.2 {\scriptsize [27.9, 49.5]} & 37.9 {\scriptsize [20.0, 51.6]} & 34.1 {\scriptsize [20.7, 50.0]} \\
J+Self+Facts & 100 {\scriptsize [99.9, 100]} & 97.2 {\scriptsize [94.6, 99.1]} & 38.3 {\scriptsize [28.7, 44.0]} & 0.0 & 0.9 {\scriptsize [0.2, 2.4]} & 14.0 {\scriptsize [9.7, 17.5]} & 16.4 {\scriptsize [14.3, 19.7]} & 42.5 {\scriptsize [31.0, 59.0]} & 38.7 {\scriptsize [17.2, 50.7]} \\
\bottomrule
\end{tabular}%
}
\caption{Outcomes of each condition on the six models that receive the real-world updates (\%; 891 updates, 3 seeds; mean over models [lowest, highest]; conditions: Table~\ref{tab:notation}, those with a plus sign: \S\ref{sec:intervene}). Target accuracy and mis-assignment (\% of all answers): the updates' direct questions, spoken ones from held-out voices; MMS: a synthesizer unseen in training. Leakage: the 755 same-relation probes. Known-fact accuracy: held-out facts that each unedited model knows; the reference is Replay, which answers in the updated models' format. Per model: Table~\ref{tab:replic}; further outcomes: Table~\ref{tab:ranges}.}
\label{tab:main}
\end{table*}

Transfer fails in both directions on all eight models. Figure~\ref{fig:transfer} shows this on the counterfactual updates as the \emph{modality gap}, the accuracy lost between an update's own input and another one, on the questions whose old fact the unedited model answers correctly through both (Appendix~\ref{app:data}). A text-input update reaches fewer spoken questions than Whisper transcripts of the same clips, by 10.9 to 86.1 points, so recognition errors explain only part of the loss; the gap is as large on F5 audio cloned from real speakers. A speech-input update loses 41.2--93.3 points when the same facts are typed, and joint updating largely closes the gap on held-out voices.

\label{sec:res-factorial}The real-world updates show the same failure on all six models (Table~\ref{tab:main}; per model: Table~\ref{tab:replic}). Text-input updates reach 100\% typed but 18.6--71.5\% spoken from held-out voices and 61.0--76.2\% from their Whisper transcripts, and speech-input updates 98.9--99.7\% spoken but 30.6--77.7\% typed. Joint updates reach both, at 100 and 94.8--99.4\%, with the same number of training examples. The loss is specific to the input modality. A held-out paraphrase of the typed question costs a text-input update 5.1--10.7 points on five models and 31.2 on Qwen3-Omni; the training wording from held-out voices costs 28.5--81.4 points (Appendix~\ref{app:transfer}). The locate-then-edit editor MEMIT shows the same gap from text to speech, but its failures are mostly unavailable answers (\citealp{meng2023massediting}; Appendix~\ref{app:scope}).

\subsection{Failures often assign the wrong updated answer}\label{sec:res-assign}
\begin{figure}[t]
\centering
\includegraphics[width=\columnwidth]{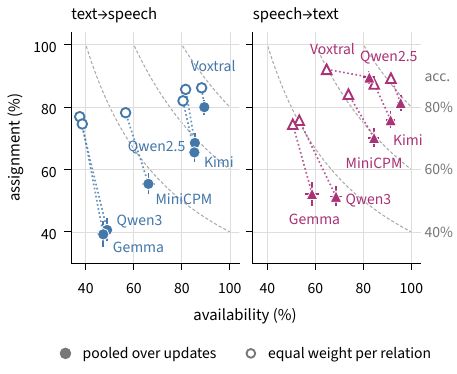}
\caption{Cross-modal transfer weakens assignment where many updates compete. Answers to the real-world updates' own direct questions in the untrained modality, for six models and three seeds; in the trained modality both rates are near 100\%. Pooled over updates (filled; bars: 95\% intervals), assignment mostly falls below availability; with equal weight per relation (hollow, joined by dotted lines), it mostly stays above. Dashed: equal accuracy (availability $\times$ assignment; exact for the pooled markers).}
\vspace{-4mm}
\label{fig:decomp}
\end{figure}

On all six models, failed cross-modal answers to the real-world updates rarely give the old fact, and none abstains. Of them, 33--80\% are mis-assigned (Table~\ref{tab:replic}). Availability survives the change of modality better than assignment, as P1 predicts, and both stay far above chance (Appendix~\ref{app:assign}). Across the six models and both directions, assignment falls below availability in 11 of 12 cases when updates are pooled, by 6.4 to 19.8 points, and in 2 of 12 with equal weight per relation, so the loss belongs to densely updated relations (Figure~\ref{fig:decomp}). Prior knowledge changes this composition, as P4 predicts. When the model knows the old fact, assignment stays at 74--99\% on all six models and in both directions, and failures lie in availability (Table~\ref{tab:ranges}). On the counterfactual updates, 80--100\% of the failed cross-modal answers give the old object in either direction, except for Gemma-4's text-input updates (43\%), as reported for image--text edits \cite{fu-etal-2026-correct}.

\begin{figure}[h]
\centering
\includegraphics[width=\columnwidth]{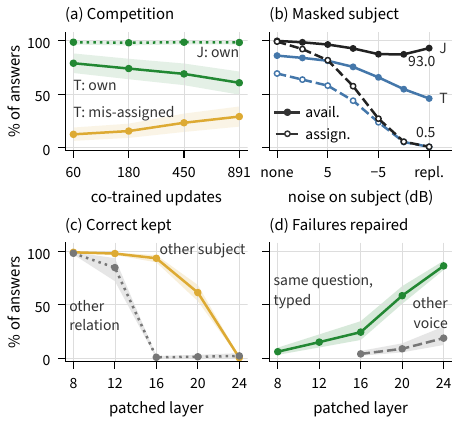}
\caption{Assignment depends on competing updates, on the spoken subject and on a late, subject-specific state (Qwen2.5-Omni, spoken questions). (a) Answers to a fixed 60-update core as more updates are co-trained. (b) Availability and assignment under white noise over the subject, up to full replacement (seed 0). (c, d) Correct answers kept and failures repaired, by layer, when the state after the question is replaced by another prompt's (text-input updates, permuted objects; other voice: the same question in the other held-out voice). Bands: 95\% bootstrap intervals. The reverse direction: Figure~\ref{fig:patching}.}
\label{fig:stress}
\vspace{-4mm}
\end{figure}

\paragraph{Co-trained updates compete.}\label{sec:res-explain}
Assignment fails most where many updates share a relation (Figure~\ref{fig:decomp}), and two controls support the role of competition. As a fixed core of 60 updates is trained within sets of up to 891 on Qwen2.5-Omni, spoken accuracy of text-input updates falls by 18.3 points, almost entirely through same-relation mis-assignment, while joint updates stay at 98--99\% (Figure~\ref{fig:stress}a). Adding updates of the same relation to this core raises mis-assignment by about 6 points more than adding as many of other relations, averaged over both directions, on both models tested (Figure~\ref{fig:competition}b), also when every condition is scored against the same list of answers (Appendix~\ref{app:assign}). The errors are systematic. When objects are permuted among subjects, a subject's errors return to the same other subject, and to the same wrong object, 1.7--2.1 times as often as under shuffling on both models (Figure~\ref{fig:competition}a).

\paragraph{Mis-assignment persists when the subject is recognized.}\label{sec:res-where}
On all six models, speech-input updates mis-assign typed questions, whose subject is spelled out, so misheard names are not the whole cause. In the other direction they matter more, as P2 predicts. The 54\% of clips whose subject Whisper's transcript misses carry 61--83\% of the text-input updates' failures, but 4.8--18.6\% of the other clips are mis-assigned as well (Table~\ref{tab:ranges}). On Qwen2.5-Omni, answering from the model's own transcription gives 99.9\% when it contains the subject (T-repair, Table~\ref{tab:reform}). Human listeners identify the subject among four names about as often on the held-out-voice clips on which T failed as on those where it succeeded (Appendix~\ref{app:data}). Degrading the spoken subject supports P2 (Figure~\ref{fig:stress}b). With the subject span replaced by noise, the jointly updated model still names an updated answer of the relation for 93.0\% of the questions, but the right one for 0.5\%, and it never abstains; for text-input updates the rates are 45.8 and 0.2\%. Replacing the role word instead costs availability more than assignment (Appendix~\ref{app:assign}).

\paragraph{The relation's answers keep their probability; the subject's own answer loses its share.}
Fixed-candidate scores agree with P3 (Table~\ref{tab:canddec}). On all five models scored and in both directions, updating raises the update objects' share of the candidate probability on same-relation probes from 37--46\% to 77--97\%, typed and spoken. On the update's own question, the subject's object holds at least 99.5\% of that mass in the trained modality but 30.2--92.8\% in the untrained one.

\paragraph{What the question asks shapes answers before its subject does.}\label{sec:res-mech}
To locate the two parts inside the model, we replace the hidden states at the template tokens after the question, one layer at a time, by those of another prompt, on the object-permuted update sets of Qwen2.5-Omni and Kimi-Audio (Figure~\ref{fig:stress} and Appendix~\ref{app:assign}). The relation and answer type act before the subject on both models and in both directions. The state of a question about the same subject's country, which changes both, overturns the correct answers at earlier layers than that of another subject's question in the same relation. At layer 20 of 28, the typed state of the same question repairs 27.9--58.5\% of the spoken failures of text-input updates. This suggests that the untrained modality lacks the later selection by subject.

\subsection{Updated answers reach outside the update}\label{sec:res-scope}\label{sec:res-collateral}
\paragraph{The leakage follows the relation.}
A leaked update object is a real person recorded as another subject's current holder, so the wrong answer is plausible and hard to spot. The unedited models almost never give one. After updating, 20--62\% of the same-relation probes and 9--48\% of the related-relation probes receive one across the six models (Tables~\ref{tab:replic} and~\ref{tab:ranges}), and 80--99\% of the leaked objects come from the probed relation, against 41--54\% expected by chance. Unrelated questions miss this leakage. At most 0.8\% of the updated subjects' non-person facts and of the unrelated probes receive an update object, and at most 0.6\% of the locality questions answered correctly before (Appendix~\ref{app:data}). Joint updating leaks more than text-input updating on every model. On Qwen2.5-Omni, the leakage does not depend on the training wording (Appendix~\ref{app:scope}). It comes with updating by training. On a 60-update core, the editor MEMIT leaks into 0.5\% of the typed probes, against 34.6\% for text-input updating (Table~\ref{tab:controls}). A text-only backbone shows the same leakage (Appendix~\ref{app:scope}).

\paragraph{The leakage follows the question across modalities.}
On all six models and in both directions, a question that leaks in the trained modality also leaks in the other in 39.0--73.3\% of cases, 1.3--1.6 times as often as expected if the two leaks were independent within each relation (Figure~\ref{fig:scope}). Of the questions leaking in both modalities, 13.6--40.3\% receive the same update object, against 0.5--2.2\% when the answers are re-paired within the relation.

\paragraph{Abstention gives way to update objects.}
The unedited models mostly do not know the current value for these subjects. Three models abstain on 11.3--58.5\% of the typed questions, the other three on at most 3.3\%. After T, S and J this abstention all but disappears on every model. Of the questions on which the first three abstained, 33--58\% receive an update object and the rest other names (Table~\ref{tab:ranges}). Replay alone also removes it but puts almost no update objects in its place (Table~\ref{tab:controls}).

\paragraph{Known facts of the relation are forgotten.}
On all six models, joint updating lowers known-fact accuracy by 38--58 points typed and 19--52 spoken beyond replay alone, and a text- or speech-input update keeps the smaller share of these facts in the modality it trains (Tables~\ref{tab:ranges} and~\ref{tab:contrasts}). The replacements are mostly other names of the relation or update objects. The forgetting also holds at larger scale on CounterFact edits, where 87.4\% of 1{,}301 known neighbor facts stay correct after replay alone and 17.2\% after text-input updating (Appendix~\ref{app:cft}).

\section{Interventions: Assignment and Scope Need Different Supervision}\label{sec:intervene}\label{sec:method}

We add training examples to T or J and ask which error each addition changes. \textbf{+Gold} adds, for each update, a question in its relation about another subject with that subject's current value as the answer, typed for T and in both modalities for J. Its matched control, \textbf{+OtherRel}, adds as many questions of other person-valued relations. \textbf{+Self} asks the +Gold questions with the unedited model's own answers to their typed form as targets, as in learning without forgetting \cite{8107520}, and so needs no gold answers. \textbf{+Facts} adds known facts of the update relations and as many unknown ones answered with ``I don't know.'', none about an evaluated subject. \textbf{+Self+Facts} combines the last two.

\begin{figure*}[t]
\centering
\includegraphics[width=\textwidth]{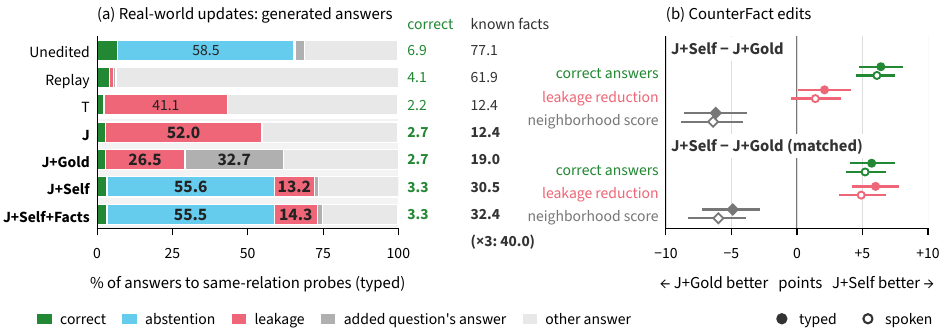}
\caption{Added same-relation questions redistribute wrong answers; unedited answers restore abstention, which J+Self+Facts keeps; on CounterFact, the neighborhood score ranks J+Gold and J+Self the other way. (a) Answers to the same-relation probes (typed; Qwen2.5-Omni). Right: \% correct on these probes and on the held-out known facts ($\times$3: relation facts weighted three times). Other conditions: Table~\ref{tab:composition}. (b) Paired differences (3 seeds; 95\% intervals over edits); J+Gold (matched) trains on J+Self's questions with gold answers (Table~\ref{tab:cft}).}
\label{fig:outcomes}
\end{figure*}

\paragraph{Joint updating improves assignment.}
On all six models, mis-assigned answers from held-out voices fall from 18--29\% after T to at most 3.8\% after J (Table~\ref{tab:main}), and accuracy on the unseen MMS synthesizer rises by 15--27 points (Table~\ref{tab:contrasts}), reaching 63--88\% where Whisper's transcript contains the subject and 22--36\% elsewhere (Table~\ref{tab:ranges}). On the two models tested, it also rises from 38.0--43.7 to 56.0--59.4\% with Parler and from 54.2--63.2 to 85.0--87.6\% with F5. It takes speech of the updates themselves. T+Gold cuts T's typed leakage on all six models (Table~\ref{tab:main}), but the spoken targets do not follow, with accuracy 1--4 points below T's (Table~\ref{tab:contrasts}).

\paragraph{Gold answers for neighbors change which wrong names appear.}
Against its matched control, J+Gold lowers the leakage into other subjects by 9--34 points on all six models, typed and spoken, with accuracy on held-out voices within 2 points of J's on five of them (Table~\ref{tab:contrasts}). Yet 88--97\% of the typed answers are wrong, because the added questions' answers take the place of the leaked ones (Figure~\ref{fig:outcomes}a). They fill 14--36\% of the typed probes, against at most 1.1\% after J (Table~\ref{tab:ranges}). It teaches little about these subjects: correct answers to typed questions rise by at most 5.4 points over J+OtherRel (Table~\ref{tab:contrasts}).

\paragraph{The unedited model's own answers recover part of its prior behavior.}
On the three models that abstained before, J+Self brings typed abstention on the same-relation probes back to within 3 points of the unedited rate (Figure~\ref{fig:outcomes}a, Table~\ref{tab:contrasts}). Because its targets are answers to typed questions, it also carries typed abstention over to spoken questions, most on Gemma-4, from 0.8 to 42.5\%. Generic ``I don't know.'' examples do not restore it (J+IDK, Table~\ref{tab:controls}). Leakage falls by more than half on all six models, typed and spoken, including the three that rarely abstain (Table~\ref{tab:replic}), so the gain is not abstention alone. It falls far more than with J+Facts, and accuracy on held-out voices stays within 2 points of J's (Table~\ref{tab:contrasts}).

\paragraph{The combination also keeps more known facts.}
J+Self already raises held-out known-fact accuracy over J on all six models, and the relation facts add about 5 points on average. Together they raise it by 6--20 points typed and 3--24 spoken (Tables~\ref{tab:main} and~\ref{tab:contrasts}) and cut related-relation leakage by 6--19 points. The cost falls on unseen synthesizers, where accuracy drops by up to 7.2 points (Tables~\ref{tab:select} and~\ref{tab:contrasts}). The ingredients are cheap to obtain: synthetic speech of the updates, the unedited model's own answers and facts it already knows.

\paragraph{On CounterFact, the neighborhood score ranks the two supervisions the other way.}
The neighborhood score \cite{meng2022locating} asks whether the gold answer outscores the new object of the probe's own update. On CounterFact's own edits, tested on Qwen2.5-Omni, J+Self and a J+Gold trained on the same questions differ only in their targets (Figure~\ref{fig:outcomes}b, Table~\ref{tab:cft}). J+Self gives 5.7 / 5.2 points more correct answers and leaks 6.0 / 4.9 points less, yet the score puts it 4.9 / 6.0 points lower, because it tests only one wrong candidate. Summed over all update objects of the relation, the same probabilities agree with generation (Appendix~\ref{app:cft}). After text-input updating, 46.1\% of the neighbors that pass still leak, against 9.2\% before, mostly another edit's object. On the real-world updates, it falls by 22--41 points after J on the five models scored (Table~\ref{tab:contrasts}) but moves by about 6 points at most under J+Gold and J+Self, whose typed leakage falls by 9--39 points. In batch updating, scope should therefore be measured against all updated answers, as generation does.

\section{Conclusion}\label{sec:conclusion}
We studied how weight-based factual updates transfer and interfere across text and speech in open SLMs, decomposing post-update behavior into availability, assignment, and scope. Updating one modality does not reliably update the other: new answers often surface but attach to the wrong subject, especially when many updates share a relation, and they spill over to subjects never updated. Training on both modalities largely restores transfer to held-out voices but widens this spillover, which the unedited model's own answers reduce, although forgotten facts return only in part. Transfer and scope are thus separate problems, and an update that looks successful on its own questions may have changed what the model says about related subjects. We therefore recommend judging updates by what the model generates, in every modality it serves, for updated subjects and their neighbors. Future work should extend this evaluation to human speech and to editing methods beyond fine-tuning, and develop updates that bind each new answer to its subject regardless of input modality.

\section*{Limitations}\label{sec:limits}
Speech for the updated facts is synthetic, which gives every update a typed and a spoken question with the same wording, so that the two differ only in modality. The gap is as large on speech cloned from real speakers (\S\ref{sec:res-transfer}); recorded human speech enters through general spoken QA, not through the updates' questions. After joint updating, accuracy is lower on unseen synthetic voices, where most failures fall on names that Whisper also misrecognizes (Table~\ref{tab:ranges}). Our claims concern updates written into the weights by training. LoRA is the standard way to batch-update a deployed model, and MEMIT, a locate-then-edit editor, shows the same gap from text to speech but mis-assigns and leaks less (\S\ref{sec:res-scope}); memory-based editors, which keep updates apart from the original weights, are not tested. The main results hold on six models; the diagnostics that explain them, such as subject masking and activation patching, run on one or two (Appendix~\ref{app:impl}). The real-world updates are spread unevenly over five person-valued relations because the recorded changes are (Appendix~\ref{app:data}), as a real batch of updates would be. We therefore vary how many updates share a relation (\S\ref{sec:res-explain}) and repeat the intervention contrasts with equal weight per relation, where each keeps its sign (Appendix~\ref{app:scope}); a separate batch with organizations as answers shows the same failures (Appendix~\ref{app:models}). Wikidata records can be wrong (a manual check confirms 41 of 50), but scoring asks whether the model returns the answer it was trained on, and leaving out the 15 updates flagged in our audit moves accuracy, mis-assignment and leakage by at most 1 point (Appendix~\ref{app:data}). Answers are text in every condition, so that only the question changes modality; speech-input updating is therefore not learning from speech alone. The language is English, and known facts of the updated relations are recovered in part (Table~\ref{tab:main}).

\section*{Ethical Considerations}
All updated facts come from public sources: Wikidata, MQuAKE-Remastered and CounterFact. SLUE-SQA-5 is used under its license and reported in aggregate. F5-TTS clones voices from eight LibriSpeech test-clean reference utterances (CC BY 4.0), for evaluation only. The speakers are volunteers who released their readings to the public domain; this release is not specific consent to voice cloning, and we did not seek separate consent. We therefore use the clones only to read factual questions to the models under test, attribute no statement to the speakers, name none of them, and do not release the audio. The F5-TTS weights are used under their non-commercial license. All models are used under their licenses. Factual updating serves to keep deployed assistants current, but the same procedures can insert false statements; we use counterfactual updates only as controlled probes and release no updated models.

\section*{Acknowledgments}
This work was supported by the National Science Foundation (NSF) under CAREER Award IIS-2533652. Xiutian Zhao is supported by the Amazon AI PhD Fellowship.

\bibliography{models,proceedings,preprints,datasets}

\appendix

\section{Implementation Details}\label{app:impl}
\begin{table*}[t]
\centering\small
\resizebox{\ifdim\width>\textwidth\textwidth\else\width\fi}{!}{%
\begin{tabular}{@{}>{\raggedright\arraybackslash}p{0.21\textwidth}>{\raggedright\arraybackslash}p{0.51\textwidth}>{\raggedright\arraybackslash}p{0.23\textwidth}@{}}
\toprule
Condition & Training examples & Purpose \\
\midrule
\multicolumn{3}{l}{\emph{Main conditions and their controls}} \\
Replay & replay only, no updates & effect of training alone \\
T & 6 typed examples per update & text-input updating \\
S & 6 spoken examples per update (6 training voices) & speech-input updating \\
J & 3 typed + 3 spoken examples per update & joint updating at the same number of examples \\
T+Gold / J+Gold & T / J + 891 same-relation questions about other subjects with their current answers (1{,}782 examples: 2 typed each for T+Gold, 1 typed + 1 spoken for J+Gold) & neighborhood supervision \\
T+OtherRel / J+OtherRel & T / J + 891 person-valued questions of other relations (1{,}782 examples) & matched controls for T+Gold / J+Gold \\
J+Self & J + the J+Gold questions with the unedited model's answers to their typed form as targets (1{,}768 examples; 7 questions whose unedited answer is empty or names an update object are dropped) & preserving abstention \\
J+Facts & J + 42 known facts (gold answer) and 42 unknown ones (``I don't know.'') of the update relations (504 examples: 3 typed + 3 spoken each; from each model's own two screens: on Qwen2.5-Omni the other 35 screened known facts and 7 of the second screen; 90 / 23 / 56 / 68 / 143 facts per class on Qwen3-Omni / Kimi-Audio / MiniCPM-o / Gemma-4 / Voxtral) & preserving known facts \\
J+Self+Facts & J + the J+Self and J+Facts examples (2{,}272 examples) & both of the above \\
J+Self+Facts$\times$3 & as above with the J+Facts examples three times (3{,}280 examples) & weight of the relation facts \\
J+Gold (matched), CounterFact & J + the questions J+Self keeps, with their true objects & same questions as J+Self, different targets \\
T-repair / J-repair & T / J with question and cloze-form update examples; J-repair speaks the question in 4 training voices & repair comparison (Tables~\ref{tab:repair}, \ref{tab:reform}) \\
\midrule
\multicolumn{3}{l}{\emph{Further variants}} \\
J$-$Replay & J's update examples without the replay & role of the replay \\
J-$p$\% & J examples for $p$\% of the updates (nested subsets), T examples for the rest & speech-supervision budget \\
Replay+IDK / J+IDK & Replay / J + ``I don't know.'' for 440 unrelated questions the unedited model cannot answer (1{,}760 examples: 2 typed + 2 spoken each) & generic abstention supervision \\
\bottomrule
\end{tabular}%
}
\caption{Conditions. Each entry lists what a condition trains in addition to the shared replay (\S\ref{sec:setup}; J$-$Replay omits it); example counts are Qwen2.5-Omni's. All tables use T / J with question-only examples and their variants, except Tables~\ref{tab:repair} and~\ref{tab:reform} (repair conditions).}
\label{tab:notation}
\end{table*}
\paragraph{Reading the tables.} Tables~\ref{tab:suite}, \ref{tab:canddec}, \ref{tab:contrasts}, \ref{tab:replic} and~\ref{tab:ranges} cover several models. The other appendix tables, and appendix numbers given without a range or a model name, are for Qwen2.5-Omni. Unless stated otherwise, tables report direct questions on the 891 real-world updates, averaged over three seeds; pairs of values are typed / spoken. Table~\ref{tab:notation} defines the conditions. The six models with real-world updates cover every language backbone among the eight. The other five receive the conditions of Table~\ref{tab:main} and their +OtherRel controls. Object permutations, patching and added updates of one kind run on Qwen2.5-Omni and Kimi-Audio, candidate and neighborhood scores on every model but Kimi-Audio, Parler and F5 audio of the real-world updates on Qwen2.5-Omni and Voxtral, and everything else on Qwen2.5-Omni.

\paragraph{Training.} Every update batch is one LoRA adapter (rank 16, $\alpha$=32, no dropout) on the attention and MLP projections of the language model, trained with AdamW for 6 epochs at batch size 16, with a 10-step warmup followed by cosine decay and a token-mean loss on the answer, which is the object string followed by the end-of-turn token. The learning rate is $5\times10^{-5}$, and $10^{-4}$ on Qwen3-Omni, whose mixture-of-experts backbone receives LoRA on the attention projections alone. Kimi-Audio generates one item at a time and trains at batch size 1 with 16 accumulation steps. The counterfactual sets use 2{,}193--3{,}409 typed replay questions, by model, and CounterFact 4{,}215; all sets use 3{,}000 spoken ones.

\paragraph{Prompts and decoding.} Typed questions end with ``Answer with the entity name only.''; spoken questions carry the same sentence as the text part of the turn, except on Gemma-4 (``Answer the question asked in the audio.'') and Kimi-Audio (``Answer the spoken question with the entity name only.''). Decoding is greedy with at most 48 new tokens.

\paragraph{Model-specific handling.} Gemma-4 has no audio encoder; a linear layer projects the raw audio into its embedding space. Its empty thought channel is stripped from replies. On Qwen3-Omni, we add an attention mask that keeps the clips of a batch separate in the audio encoder. MiniCPM-o answers spoken turns inside its speech delimiter tokens, and no gradient passes through its frozen audio merge. All models are trained with SDPA attention and evaluated with it, except Gemma-4, which is evaluated with eager attention because SDPA gives wrong next-token scores at the end of some of its bare prompts.

\paragraph{Speech.} Real-world updates are trained in six Kokoro voices (\texttt{af\_bella}, \texttt{am\_adam}, \texttt{bf\_isabella}, \texttt{bm\_lewis}, \texttt{af\_nicole}, \texttt{am\_eric}) and evaluated in two disjoint ones (\texttt{af\_heart}, \texttt{bm\_george}). The counterfactual sets use the first four training voices and four evaluation voices (adding \texttt{am\_michael} and \texttt{bf\_emma}). The 3{,}000 spoken replay questions use four training voices, one voice per question. MMS-TTS has one voice, with digits spelled out; Parler-TTS cycles over six named speakers.


\section{Data and Measurement}\label{app:data}
\paragraph{Update sets.} The real-world updates were retrieved on 2026-10-16; the two with start dates in 2026-11 are announced appointments. Updates whose new holder Qwen2.5-Omni already names are dropped; the other five models name 3--6 of the remaining new holders in their answers to typed questions. The five relations hold 532, 201, 85, 44 and 29 updates. No relation is capped, so the sizes reflect how many such changes Wikidata records in the period, and a real batch of updates would be uneven in the same way. The imbalance also makes the competition within a relation visible, and \S\ref{sec:res-explain} varies the number of co-trained updates while the evaluated ones stay fixed. Before updating, the six models name the recorded former holder of 37--137 updates in their answers to the typed question. For 203 updates Wikidata also lists a more recent holder, whom each model names for at most five. Counterfactual updates are trained with four examples per fact: four typed for T, one in each of four voices for S, and two typed and two spoken for J. The non-person updates are described in Appendix~\ref{app:models}.

\paragraph{Audit of the real-world updates.} Re-queried on 2026-11-04, the statement is still current for 876 of the 891; 9 ended after retrieval and 6 were corrected in Wikidata since. In a manual check of 50 random updates against news and official announcements, 41 are correct at retrieval, 5 outdated, 1 filed under the wrong relation and 3 unresolved. Every condition trains the same targets, so comparisons between conditions do not depend on the updates being true; without the 15 flagged updates, spoken accuracy, mis-assignment and leakage stay within 1 point of the full set. No subject--relation pair occurs twice; 29 objects are shared by two updates (18 within a relation), and an answer naming one counts as correct for the queried update.

\paragraph{Sources of the unrelated questions.} Replay and the 600 locality questions come from one pool, the 6{,}184 single-hop questions of MQuAKE-Remastered that Qwen3-8B answers correctly without reasoning, with the dataset's answers. The 600 locality questions are held out, and 13 of them share an update's relation; the other 5{,}584 are the typed replay, and 3{,}000 of these are also the spoken replay. The neighborhood probes, the added same-relation questions, the known and unknown facts and the 440 questions answered with ``I don't know.'' are Wikidata facts put into one question template per relation. Same-relation and unrelated probes ask about subjects outside every update, and no probe's correct answer is an update object. The 2{,}973 neighborhood probes add 884 questions about the updated subjects' non-person facts and 1{,}076 about unrelated facts to the same- and related-relation probes of \S\ref{sec:setup}; no update example or added question asks a probe. Of the 1{,}076 unrelated probes, 600 have non-person and 476 person answers, disjoint from the 600 locality questions. The two sources overlap slightly; 22 typed replay questions ask the facts of 18 updates, mostly with an earlier answer, and the typed replay asks the fact of 31 of the 2{,}973 probes and of none of the held-out known facts. All conditions share this replay, and without these updates and probes the target accuracy of T, S, J, J+Self and J+Self+Facts changes by at most 0.7 points and their same-relation leakage by at most 0.9.

\paragraph{Scoring.} An answer is the first line of the output, and it names an object when it contains one of the object's aliases (case-insensitive, word-bounded). Accuracy, availability and assignment are ratios of answer counts pooled over updates, voices and seeds. Answer composition counts each answer once, under its first matching label, against one fixed label set: a target question's answer as its own object, another update's object of the same or of another relation, the old object, an abstention or other; a probe's answer as correct, an abstention, an update object, an added question's answer (\S\ref{sec:intervene}) or other. No target answer after T, S, J or J+Self+Facts matches both an abstention phrase and an update object. Intervals are 95\% bootstrap over updates (answers seed-averaged per update; paired differences clustered by update). Differences and ratios are computed from unrounded values, so they can differ by 0.1 from differences of rounded entries.

\paragraph{Modality gap.} For a query input $p$, the gap is $\mathrm{Acc}_{p_0}(K_p)-\mathrm{Acc}_p(K_p)$, where $p_0$ is the update's own input (text for text-input and joint updates, held-out voices for speech-input updates) and $K_p$ holds the (question, voice) units whose old fact the unedited model answers correctly through both $p_0$ and $p$, so that its own accuracy difference is zero on $K_p$. The difference between a spoken question and its Whisper transcript is taken on units known through both.

\paragraph{Abstention and answer labels.} An answer counts as an abstention when it is empty or contains a word-bounded phrase of not knowing or declining (``don't know'', ``not sure'', ``unknown'', ``no information'', ``cannot'', ``unable'', ``not available'', ``sorry'', ``not aware'', ``none'', ``do not have information'', ``is not a recognized'', ``is not provided'' or ``is not specified'', ``does not exist'', ``is a fictional'', ``does not have a'' followed by the asked role, or an answer opening with ``there is no'' or ``no such''). Two annotators, blind to model, condition and automatic label, judged for 496 answers to same-relation probes (four models, stratified by automatic category; seed 0) whether each names a given reference and whether it declines. They agree at $\kappa$ = 0.959 and 0.922 on the 494 answers both labeled, and the automatic label matches their consensus on 469 of 472 answers (99.4\%; at least 94.4\% in every model and category).

\paragraph{Listening test.} Two listeners judged 375 of 376 spoken target questions, sampled 47 per synthesizer and outcome of the text-input update on that clip, and chose the question's subject among four same-relation names (the subject and the three closest in spelling) or ``could not make it out''; on the 76 clips both heard they chose the same option for 88.2\% (Cohen's $\kappa$ = 0.54 on whether the subject was identified, low because both identify it on most clips). With held-out voices and F5, listeners identify the subject about as often when the update failed as when it succeeded, at 96.4 against 96.5\% and 93.0 against 94.7\%. On MMS and Parler they identify it on 67.9 and 55.4\% of the failed clips, against 94.6 and 92.9\% of the others, so these failures partly reflect clips that are hard to understand. Whisper's transcript contains the subject of 10 of the 46 failed held-out-voice clips that were judged, so the Whisper criterion for recognized questions is conservative.

\section{Transfer}\label{app:transfer}

\paragraph{Wording and input modality.} On Qwen2.5-Omni, the paraphrase costs a text-input update 5.9 points [5.0, 6.9] and its assignment 2.0, the spoken question 41.5 [38.6, 44.2]. Speech-input updates lose 3.0--26.0 points on a spoken paraphrase and 21.7--68.7 on the training wording typed. Pooled over updates, the change of modality costs more assignment than availability, except for Voxtral's speech-input updates. Whisper transcripts help only in part (Table~\ref{tab:select}), because Whisper also misses many of the rare names and transcribes the subject in 46.0\% of the clips.

\paragraph{Input variability and budget.} On Qwen2.5-Omni, six voices instead of one help a speech-input update reach typed questions, whereas varied wording barely helps a text-input update reach spoken ones (Table~\ref{tab:select}, lower block). Speech supervision acts largely update by update. With spoken examples for only some updates, those reach 98.7--99.1\% from held-out voices, like joint updates, and the rest 61.8--63.6\%, like text-input ones. Across 2 to 10 epochs and LoRA ranks 8 to 64 (seed 0), the gap and the scope effects persist. Text-input updates reach 53.3--65.8\% of their spoken questions, joint updates leak more than text-input ones, and abstention stays at 0\%.

\paragraph{Counterfactual updates.} Table~\ref{tab:suite} gives accuracies on all updates. Paired by clip, the spoken question costs a text-input update 10.9 [7.5, 14.8] to 86.1 [82.6, 89.7] points more than its Whisper transcript. Its gap is 16.8--91.5 points on F5 audio, against 16.5--92.7 on held-out voices. After joint updating, the gap is at most 3.6 points on held-out voices, 1.5--18.0 on F5 and 12.4--37.7 on MMS.

\paragraph{Familiarity.} We test familiarity on all eight models with 392 counterfactual updates of stable Wikidata facts, comparing those whose old answer the model itself gives before updating, to both the typed and the spoken question, with those where it gives it to neither. Familiarity eases text$\to$speech transfer on six of the eight. The old fact returns from the other modality almost only where the model knew it, in 32.2--82.8\% of the failed typed answers after speech-input updates and 15.2--57.0\% of the failed spoken ones after text-input updates, against at most 5.2\% where it did not; the remaining failures are co-trained objects and other names. Real-world updates whose former holder the model names transfer better on all six models, by 9.9--35.7 points on spoken questions, likely because their new holders are plausible and often known figures.

\begin{table*}[t]
\centering\small
\resizebox{0.7\textwidth}{!}{%
\begin{tabular}{lrcccccccc}
\toprule
 & & \multicolumn{3}{c}{Text-input (T)} & \multicolumn{3}{c}{Speech-input (S)} & \multicolumn{2}{c}{Joint (J)} \\
\cmidrule(lr){3-5}\cmidrule(lr){6-8}\cmidrule(lr){9-10}
Model & $n$ & Kokoro & MMS & F5 & Typed & Kokoro & F5 & Kokoro & F5 \\
\midrule
Qwen2.5-Omni-7B & 122 & 59.0 & 42.1 & 63.4 & 54.9 & 99.9 & 92.6 & 98.2 & 92.9 \\
Qwen3-Omni-30B-A3B & 188 & 6.9 & 3.7 & 8.0 & 5.3 & 98.7 & 86.7 & 95.3 & 87.4 \\
Audio Flamingo Next & 129 & 41.9 & 25.8 & 41.6 & 41.3 & 99.4 & 89.1 & 97.8 & 87.6 \\
Kimi-Audio-7B & 169 & 30.3 & 21.3 & 32.1 & 30.4 & 99.7 & 95.5 & 98.4 & 94.5 \\
MOSS-Audio-8B & 168 & 33.5 & 22.6 & 30.4 & 13.7 & 99.2 & 86.1 & 95.2 & 84.3 \\
MiniCPM-o-4.5 & 175 & 40.5 & 30.5 & 43.4 & 27.8 & 99.2 & 92.6 & 96.7 & 92.2 \\
Gemma-4-12B & 130 & 49.6 & 19.7 & 33.8 & 29.5 & 99.2 & 78.5 & 95.7 & 71.3 \\
Voxtral-Small-24B & 164 & 79.4 & 55.3 & 78.0 & 46.1 & 99.9 & 96.5 & 99.6 & 97.2 \\
\bottomrule
\end{tabular}%
}
\caption{T, S and J on counterfactual updates about familiar entities for all eight models. New answers (\%); $n$ = updates; typed accuracy of the text-input and joint updates, 99.8--100.0\% on every model, is omitted; Kokoro = held-out voices.}
\label{tab:suite}
\end{table*}
\begin{table*}[t]
\centering\small
\setlength{\tabcolsep}{3.5pt}
\resizebox{0.9\textwidth}{!}{%
\begin{tabular}{lccccccccc}
\toprule
 & \multicolumn{2}{c}{Typed target} & \multicolumn{5}{c}{Spoken target} & Mis-assigned & Leakage, related relation \\
\cmidrule(lr){2-3}\cmidrule(lr){4-8}\cmidrule(lr){9-9}\cmidrule(lr){10-10}
Condition & direct & para & Kokoro & Whisper & MMS & Parler & F5 & typed / spoken & typed / spoken \\
\midrule
Unedited model & -- & -- & -- & -- & -- & -- & -- & -- & 0.0 / 0.0 \\
Replay (no updates) & -- & -- & -- & -- & -- & -- & -- & -- & 1.2 / 0.4 \\
T: text (6) & 100 & 94.1 & 58.5 & 69.9 & 30.4 & 38.0 & 54.2 & 0.0 / 26.9 & 33.1 / 27.1 \\
\quad T+OtherRel & 100 & 93.3 & 58.3 & 69.9 & 29.6 & 37.3 & -- & 0.0 / 27.1 & 35.0 / 25.6 \\
\quad T+Gold & 100 & 92.6 & 55.6 & 67.0 & 28.6 & 35.6 & -- & 0.0 / 18.1 & 30.4 / 19.9 \\
S: speech (6) & 77.7 & 72.6 & 99.5 & 74.3 & 45.9 & 56.6 & 85.9 & 17.8 / 0.4 & 31.9 / 42.8 \\
J: text + speech (3 + 3) & 100 & 97.0 & 98.8 & 80.6 & 45.3 & 56.0 & 85.0 & 0.0 / 0.9 & 38.6 / 38.6 \\
\quad J+OtherRel & 100 & 97.3 & 98.4 & 80.4 & 44.7 & 54.8 & -- & 0.0 / 1.3 & 40.1 / 41.0 \\
\quad J+Gold & 100 & 96.1 & 97.9 & 76.6 & 42.6 & 51.3 & -- & 0.0 / 0.9 & 31.1 / 26.4 \\
\quad J+Self & 100 & 93.6 & 97.0 & 69.1 & 40.6 & 49.4 & 78.2 & 0.0 / 0.6 & 28.6 / 26.4 \\
\quad J+Facts & 100 & 97.0 & 98.6 & 79.2 & 46.1 & 55.6 & -- & 0.0 / 1.0 & 37.7 / 36.6 \\
\quad J+Self+Facts & 100 & 94.3 & 97.1 & 69.7 & 39.5 & 48.8 & 78.4 & 0.0 / 0.5 & 24.0 / 23.3 \\
\midrule
T with six typed wordings & 100 & 99.9 & 62.9 & 71.2 & 33.1 & 41.5 & -- & 0.0 / 26.9 & -- \\
S with one voice, six times & 59.8 & 53.5 & 86.0 & 57.9 & 35.5 & 44.0 & -- & 28.3 / 10.8 & -- \\
J for 25\% of the updates (J-25\%) & 100 & 94.5 & 71.1 & 73.2 & 35.3 & 43.3 & -- & 0.0 / 23.3 & -- \\
J for 50\% of the updates (J-50\%) & 100 & 96.0 & 80.5 & 75.4 & 38.1 & 47.6 & -- & 0.0 / 15.9 & -- \\
J for 75\% of the updates (J-75\%) & 100 & 96.4 & 90.2 & 78.1 & 41.2 & 51.3 & -- & 0.0 / 8.1 & -- \\
\bottomrule
\end{tabular}%
}
\caption{Target accuracy by update and query modality (\%; 95\% intervals over updates within $\pm$3 points). Left: new answers on direct target questions, typed (also held-out paraphrases) and spoken (Kokoro: held-out voices; Whisper: the same model on Whisper transcripts). Mis-assigned: \% of all answers to the direct questions, spoken ones from held-out voices. Right: leakage on the 258 related-relation probes, typed / spoken; same-relation probes: Table~\ref{tab:composition}. Lower block: variants of the update examples. --: not evaluated.}
\label{tab:select}
\end{table*}

\section{Assignment}\label{app:assign}
\paragraph{Chance levels.} Neither rate is inflated by the number of update objects. Before updating, the six models name an updated answer of the relation for 3--11\% of the updates' questions, against 47--96\% in the untrained modality after a text- or speech-input update. Shuffling the available answers within each relation would leave assignment at 0.6--0.8\%, against 39--90\%.

\begin{figure}[t]
\centering
\includegraphics[width=\columnwidth]{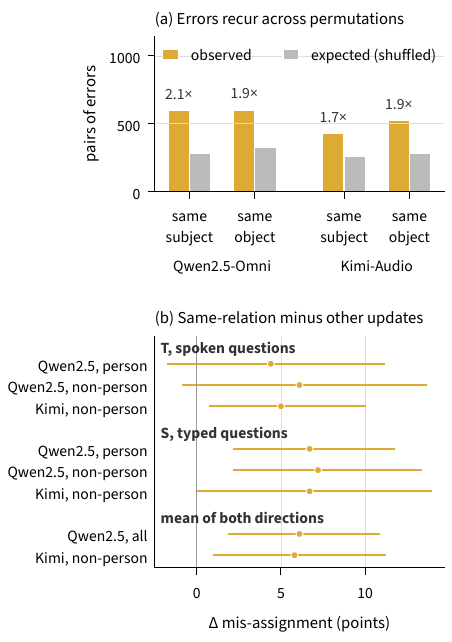}
\caption{What the wrong answer follows, and which added updates compete (Qwen2.5-Omni unless a model is named). (a) Pairs of errors on one subject whose answers belong to the same other subject or are the same object, across eight object permutations of 32 head-coach updates (24 adapters per model); expected: wrong objects shuffled within each adapter; ratio above the bars. (b) 220 updates of one kind added to a 60-update core: same-relation mis-assignment in the untrained modality after adding same-relation updates minus after adding as many other person-valued or non-person updates, per direction and averaged over both (3 seeds, 95\% bootstrap over the core).}
\label{fig:competition}
\end{figure}

\paragraph{Permutations.} Text-input updates reach held-out voices on 64.4\% of the permutation sets' questions, and 86\% of the failures return another object of the set. Figure~\ref{fig:competition}a rests on 6{,}564 error pairs on Qwen2.5-Omni and 5{,}072 on Kimi-Audio.

\paragraph{Competition.} On the nested sets (Figure~\ref{fig:stress}a), spoken accuracy of text-input updates falls by 18.3 points [11.9, 25.6] from 60 to 891 updates and typed accuracy of speech-input updates by 7.2 [0.6, 14.4]. Recognition does not explain the fall, since the sets are compared on the same clips. The answers move to the co-trained updates rather than to the relation's names in general. Of the core's correct answers to spoken questions, 75.7\% stay correct and 15.5\% switch to an added same-relation object, while same-relation objects of real-world updates outside the adapter's set almost never appear, with at most 0.04 answers per 1{,}000 questions per object, against 0.8--5.0 for co-trained ones. With added updates of one kind (Figure~\ref{fig:competition}b), the contrast averaged over both directions and comparison sets is 6.1 points [1.9, 10.8] on Qwen2.5-Omni and 5.8 [1.0, 11.2] on Kimi-Audio; for Qwen2.5-Omni's text-input updates alone it is 5.3 [$-$1.1, 12.2]. The effect does not come from the longer list of answers that count as mis-assigned. With one fixed list for every condition, holding the core's and all added sets' answers, it is the same, at 6.1 [1.9, 10.7] and 5.8 points [1.0, 11.4]. The core's own accuracy falls more as well, by 3.6 [$-$0.1, 7.8] and 6.5 points [1.0, 12.4]. The added sets match examples per update and replay but not the frequency of individual answers, which varies little in the real-world updates. Object frequency does not explain the effect. Of the 873 relation--object pairs, 855 belong to one subject and receive 92--98\% of the wrong answers, and how often the unedited model names an object does not predict it.

\paragraph{Recognition.} Recognizing the subject changes assignment far more than availability (Table~\ref{tab:recog}). On recognized clips, speech-input updates still exceed text-input ones by 11--16 points with every synthesizer. Of the failures of text-input updates on misrecognized questions, 41--72\% over the six models yield a same-relation update's object.

\begin{table}[t]
\centering\small
\resizebox{\columnwidth}{!}{%
\begin{tabular}{llcccc}
\toprule
Update & Speech & recognized (\%) & availability & assignment & accuracy \\
\midrule
T & Held-out voices & 46.0 & 92.4 / 79.5 & 90.9 / 46.4 & 84.0 / 36.9 \\
T & MMS & 22.2 & 81.0 / 69.0 & 91.9 / 25.8 & 74.4 / 17.8 \\
T & Parler & 27.9 & 85.3 / 72.0 & 93.7 / 30.2 & 79.9 / 21.8 \\
T & F5 & 44.3 & 91.1 / 77.8 & 89.9 / 41.3 & 81.9 / 32.1 \\
\midrule
S & Held-out voices & 46.0 & 100.0 / 99.8 & 99.9 / 99.3 & 99.9 / 99.1 \\
S & MMS & 22.2 & 92.4 / 88.6 & 92.5 / 39.0 & 85.5 / 34.6 \\
S & Parler & 27.9 & 96.3 / 88.9 & 96.4 / 47.9 & 92.8 / 42.6 \\
S & F5 & 44.3 & 99.3 / 96.5 & 98.1 / 79.5 & 97.5 / 76.7 \\
\midrule
J & Held-out voices & 46.0 & 99.8 / 99.6 & 99.6 / 98.7 & 99.4 / 98.4 \\
J & MMS & 22.2 & 91.8 / 87.7 & 94.5 / 38.1 & 86.7 / 33.4 \\
J & Parler & 27.9 & 96.9 / 87.1 & 96.5 / 47.5 & 93.6 / 41.4 \\
J & F5 & 44.3 & 99.2 / 95.7 & 98.5 / 78.3 & 97.7 / 74.9 \\
\bottomrule
\end{tabular}%
}
\caption{Availability, assignment and accuracy (\%) on direct spoken questions, recognized / misrecognized (recognized: Whisper's transcript of the same clip contains the subject). The split is correlational, since the clips also differ in subject and synthesizer.}
\label{tab:recog}
\end{table}
\begin{table}[t]
\centering\small
\resizebox{\ifdim\width>\columnwidth\columnwidth\else\width\fi}{!}{%
\begin{tabular}{lcc}
\toprule
 & Kokoro & MMS \\
\midrule
Direct answer to the spoken question & 60.4 & 31.6 \\
Transcribe, then answer (text only) & 82.2 & 51.7 \\
ASR cascade (Whisper) & 70.5 & 33.3 \\
\midrule
Recognized questions: direct / transcribe & 73.7 / 99.9 & 64.5 / 99.6 \\
Recognized questions (share) & 65\% & 38\% \\
\bottomrule
\end{tabular}%
}
\caption{Direct answers to spoken questions vs.\ answering the model's own transcription of the same clip, for the text-input update trained on question and cloze examples (T-repair; re-run within this analysis in different batches, hence 60.4 here vs.\ 60.5\% in Table~\ref{tab:repair}). New answers (\%); recognized = the transcription contains the question's subject.}
\label{tab:reform}
\end{table}

\paragraph{Masking.} With the role word instead of the subject replaced by noise at speech level (Figure~\ref{fig:stress}b; seed 0), availability falls from 86.0 to 53.3\% and assignment from 69.3 to 52.5\% for text-input updates, and from 99.8 to 79.6\% and 99.2 to 86.5\% for joint ones. Spans come from Whisper word timestamps, and one of the 1{,}782 clips could not be aligned.

\paragraph{Fixed-candidate scores on the full update set.} Table~\ref{tab:canddec} scores each candidate in one fixed list $C_r$ per relation as the complete answer. The list holds up to 40 of the relation's update objects, up to 40 answers of added same-relation questions and 20 names from other relations, plus the update's own object on its own question. With $\hat p(c\mid q)$ normalized over $C_r$, the mass on update objects is $M(q)=\sum_{o\in\mathcal{O}_r\cap C_r}\hat p(o\mid q)$; the relation-level gain is the mean of $\log M(q)$ minus its unedited value over the same-relation probes, and \emph{shift kept} is its ratio untrained / trained modality; the own share is $\hat p(o_{\text{new}}\mid q)/M(q)$ on the update's own question. Per relation and object, the relation-level gain correlates across modalities at 0.80--0.98. The normalization hides names outside $C_r$. On Gemma-4, update objects hold 96--97\% of the candidate probability on the updates' own spoken questions, while 47.3\% of its generated answers name one.

\begin{table}[t]
\centering\small
\resizebox{\ifdim\width>\columnwidth\columnwidth\else\width\fi}{!}{%
\begin{tabular}{llccc}
\toprule
 & & \multicolumn{2}{c}{Relation level} & Subject level \\
\cmidrule(lr){3-4}\cmidrule(lr){5-5}
Model & Update (seeds) & mass & shift kept & own share \\
\midrule
Qwen2.5-Omni & T (2) & 90.6 / 91.2 & 0.90 & 100.0 / 73.2 \\
Qwen2.5-Omni & S (2) & 91.4 / 93.8 & 1.06 & 88.8 / 99.7 \\
Qwen3-Omni & T (2) & 78.5 / 77.0 & 0.89 & 100.0 / 52.0 \\
Qwen3-Omni & S (1) & 80.5 / 86.5 & 1.00 & 73.3 / 99.5 \\
MiniCPM-o & T (2) & 85.6 / 85.4 & 0.99 & 100.0 / 61.1 \\
MiniCPM-o & S (1) & 83.8 / 91.1 & 0.85 & 82.8 / 99.6 \\
Gemma-4 & T (2) & 91.8 / 89.6 & 0.82 & 100.0 / 30.2 \\
Gemma-4 & S (1) & 92.9 / 97.0 & 1.09 & 61.7 / 99.8 \\
Voxtral & T (2) & 84.8 / 83.9 & 0.78 & 100.0 / 79.3 \\
Voxtral & S (1) & 87.4 / 91.6 & 1.14 & 92.8 / 99.7 \\
\bottomrule
\end{tabular}%
}
\caption{Fixed-candidate scores (seeds in parentheses; columns defined in the text). Relation level: same-relation probes, typed / spoken (mass of the unedited models: 37.3--41.8 / 41.9--46.3\%). Subject level: the update's own question, typed / spoken.}
\label{tab:canddec}
\end{table}

\begin{figure}[t]
\centering
\includegraphics[width=\columnwidth]{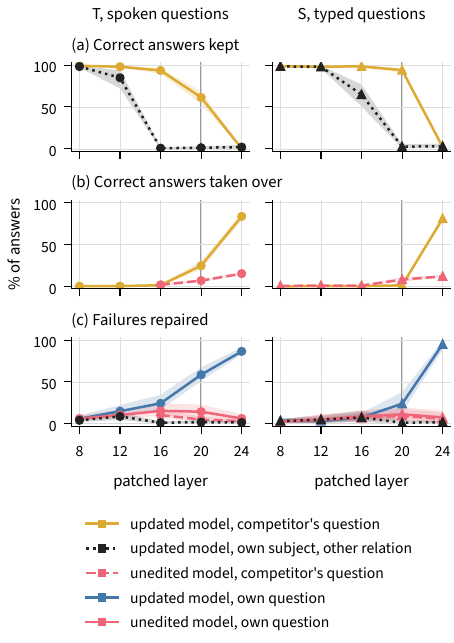}
\caption{Layer-wise sensitivity to subject and relation information under activation patching (Qwen2.5-Omni, permutation sets, 24 adapters per direction). The states after the question are replaced by those of a run in the other modality; competitor: another subject of the same relation; other relation: the same subject's country. (a) Correct cross-modal answers that stay correct. (b) Correct answers turned into the competitor's object. (c) Cross-modal failures that give the own object after the patch. Shaded: 95\% bootstrap intervals over subjects; gray line: layer 20.}
\label{fig:patching}
\end{figure}

\paragraph{Where the answer is selected.} We patch the output of layers 8, 12, 16, 20 and 24 (of 28; Kimi-Audio: 16, 20 and 24) at the instruction and chat-template tokens that follow the question in both prompts, aligned from the end so that audio frames and question tokens are never patched. Both on questions of the real-world updates recognized correctly but answered wrongly and on the permutation sets (480 failed answers to spoken questions and 768 correct ones, up to 32 per adapter), the subject's answer is selected between layers 16 and 24 (Figure~\ref{fig:patching}). On the real-world questions, the typed state of the same question repairs 40.6\% of 298 failures at layer 20, that of another question 3.0\%. The patches localize stages of the computation, not the components that store the facts. Speech-input updates on typed questions select the answer in the same window but later. At layer 24 the answer is already computed and a patch can inject it, so the localization rests on the contrasts at layers 16--20. Kimi-Audio's typed and spoken prompts share two template tokens after the question, which are the ones patched, and patching a state with itself leaves its accuracy unchanged. There, at layer 20, 84.6\% [79.7, 88.5] of the correct answers to spoken questions survive the state of another subject's question in the same relation, but 1.2\% [0.0, 3.5] that of the same subject's country question, and the typed state of the same question repairs 27.9\% [20.0, 38.1] of the failures; at layer 24, 0.5, 1.3 and 90.9\%.

\section{Scope}\label{app:scope}
\paragraph{Relation and wording.} Every intervention contrast in \S\ref{sec:intervene} keeps its sign with equal weight per relation and without the largest relation; with equal weight, J+Gold $-$ J+OtherRel is $-$17.5 / $-$23.0 points and T+Gold $-$ T+OtherRel $-$12.9 / $-$10.1, and the intervals exclude zero, also without the largest relation. Paraphrased questions leak as often as those in the training wording, 43.8 against 41.1\% for text-input updates, and training with six wordings leaks no less than with one, at 44.9 / 47.4 against 41.1 / 42.9\%.

\begin{figure}[t]
\centering
\includegraphics[width=\columnwidth]{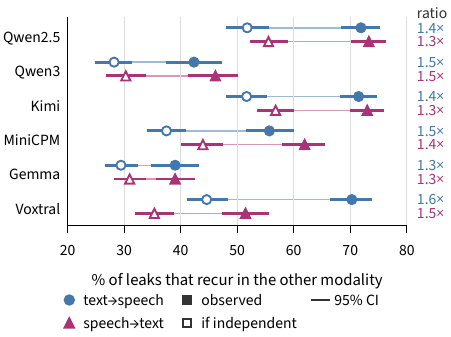}
\caption{Leakage recurs in the other modality. Filled: share of leaking questions that also leak in the other modality; hollow: expected if the two leaks were independent within each relation; right: their ratio.}
\label{fig:scope}
\end{figure}

\paragraph{Leakage in both modalities.} Figure~\ref{fig:scope} shows the recurrence per model and direction. Typed leakage raises the relation's rate of spoken leaks in 368 of 369 combinations of model, condition and relation with at least 10 typed leaks.

\paragraph{Controls.} Without replay (J$-$Replay), target accuracy and leakage are unchanged (Table~\ref{tab:controls}), and at most 0.8\% of the unrelated and non-person probes receive an update object. A text-only backbone (Qwen2.5-7B-Instruct, spoken replay examples given as typed questions) shows the same leakage and forgetting. MEMIT shows the same cross-modal gap and also removes abstention, but puts names outside the update set in its place. Its spoken failures on the 60-update core are unavailable answers; availability is 45.0\% and assignment 96.3\%, against 91.1 and 86.6\% for text-input updating. On all 891 updates in one batch it writes under a third of them and keeps 62.9 / 55.3\% of the unrelated questions the unedited model answers correctly, against 91.6 / 84.8\% for J. It follows \citet{meng2023massediting}: MLP output projections of layers 4--8, the update question in the evaluation's chat format as rewrite prompt with the subject's last token as key, 25 gradient steps for the target vectors (learning rate 0.5, KL factor 0.0625, weight decay $10^{-3}$, norm clamp 4), key second moments from 100{,}000 WikiText-103 paragraphs \cite{merity2017pointer} and update weight 15{,}000.

\begin{table}[t]
\centering\small
\resizebox{\columnwidth}{!}{%
\begin{tabular}{lccccc}
\toprule
 & Target & \multicolumn{2}{c}{Same-relation questions} & Known facts & Unrelated \\
\cmidrule(lr){3-4}
Training & typed / spoken & abstain & update object & correct & correct \\
\midrule
\multicolumn{6}{l}{\emph{Qwen2.5-Omni, 891 updates}} \\
Unedited model & -- & 58.5 / 51.3 & 0.5 / 1.1 & 75.7 / 74.3 & 59.5 / 48.3 \\
Replay & -- & 0.0 / 0.0 & 1.3 / 2.0 & 63.8 / 57.1 & 90.3 / 76.2 \\
\quad Replay+IDK & -- & 60.4 / 58.2 & 0.4 / 0.3 & 58.1 / 49.5 & 90.4 / 75.9 \\
J & 100 / 98.8 & 0.0 / 0.0 & 52.0 / 58.9 & 19.0 / 15.7 & 89.1 / 76.1 \\
\quad J+IDK & 100 / 98.9 & 0.1 / 0.3 & 52.9 / 58.5 & 21.0 / 19.0 & 87.9 / 75.8 \\
\quad J$-$Replay & 100 / 98.2 & 0.0 / 0.0 & 51.1 / 60.6 & 6.7 / 3.8 & 52.9 / 34.5 \\
MEMIT & 29.9 / 17.2 & 0.0 / 0.0 & 1.4 / 1.3 & 13.3 / 20.5 & 43.3 / 37.7 \\
\midrule
\multicolumn{6}{l}{\emph{Qwen2.5-Omni, 60-update core}} \\
T & 100 / 78.9 & -- & 34.6 / 28.2 & 55.2 / -- & 91.1 / 77.1 \\
J & 100 / 98.6 & -- & 39.3 / 46.4 & 55.2 / -- & 91.3 / 76.6 \\
MEMIT & 78.3 / 43.3 & 2.6 / 12.6 & 0.5 / 1.2 & 68.6 / 67.1 & 59.7 / 48.3 \\
\midrule
\multicolumn{6}{l}{\emph{Qwen2.5-7B-Instruct (text only), 891 updates, typed}} \\
Unedited model & -- & 6.8 & 0.4 & 100.0 & -- \\
Replay & -- & 0.0 & 1.4 & 83.3 & -- \\
T & 100 & 0.0 & 44.4 & 20.0 & -- \\
\bottomrule
\end{tabular}%
}
\caption{Controls (\%, typed / spoken). Known facts: all 70 screened facts (Table~\ref{tab:composition}: the 35 held-out ones; text-only backbone: the 50 it answers). Unrelated: 600 locality questions, scored in the terse format that the replay teaches and the unedited model and MEMIT do not use. MEMIT on the core: one run; leakage of T and J on the core: seed 0. --: not run or not applicable.}
\label{tab:controls}
\end{table}

\paragraph{Known facts.} The reference depends on the answer format. Unedited Qwen2.5-Omni answers 98.6\% of its 70 known facts in its own format (one answer changed when re-asked), 91.4\% as the plain question and 75.7\% in the terse format of the updated models, against which they are compared. The forgetting does not depend on the format, since the updated models keep 22--35\% when asked the plain question. J+Facts and J+Self+Facts train on the screened facts that are not held out plus those of a second screen of 1{,}634 facts (4--83 by model), so they are scored on the held-out ones only.

\paragraph{Unrelated questions.} Without spoken replay, speech-input updates leak into unrelated spoken questions while typed ones stay clean, 19.2 against 1.3\% on counterfactual updates; spoken replay, used in every main-text condition, removes this. On the recorded human questions of SLUE-SQA-5, updated models stay within 1.5 points of the unedited one.

\section{Interventions}\label{app:interv}

\begin{table*}[t]
\centering
\resizebox{0.9\textwidth}{!}{%
\begin{tabular}{lcccccccccccc}
\toprule
 & \multicolumn{5}{c}{Same-relation, typed} & \multicolumn{5}{c}{Same-relation, spoken} & \multicolumn{2}{c}{Known: correct} \\
\cmidrule(lr){2-6}\cmidrule(lr){7-11}\cmidrule(lr){12-13}
Condition & corr. & abst. & upd. & added & other & corr. & abst. & upd. & added & other & typed & spoken \\
\midrule
Unedited model & 6.9 & 58.5 & 0.5 & 2.9 & 31.1 & 6.8 & 51.3 & 1.1 & 3.4 & 37.5 & 77.1 & 65.7 \\
Replay & 4.1 & 0.0 & 1.3 & 0.9 & 93.7 & 4.2 & 0.0 & 2.0 & 1.3 & 92.5 & 61.9 & 54.3 \\
T: text & 2.2 & 0.1 & 41.1 & 0.0 & 56.5 & 2.9 & 0.0 & 42.9 & 0.1 & 54.0 & 12.4 & 22.9 \\
\quad T+OtherRel & 2.2 & 0.0 & 41.9 & 0.2 & 55.7 & 2.5 & 0.0 & 43.0 & 0.1 & 54.4 & 12.4 & 21.0 \\
\quad T+Gold & 2.7 & 0.0 & 20.7 & 29.6 & 47.0 & 2.6 & 0.0 & 24.5 & 22.3 & 50.6 & 21.9 & 21.0 \\
S: speech & 3.1 & 0.0 & 50.4 & 0.1 & 46.4 & 2.5 & 0.0 & 57.8 & 0.1 & 39.6 & 29.5 & 11.4 \\
J: text + speech & 2.7 & 0.0 & 52.0 & 0.1 & 45.1 & 2.5 & 0.0 & 58.9 & 0.1 & 38.5 & 12.4 & 11.4 \\
\quad J+OtherRel & 2.7 & 0.0 & 52.4 & 0.2 & 44.7 & 2.5 & 0.0 & 59.1 & 0.1 & 38.3 & 17.1 & 12.4 \\
\quad J+Gold & 2.7 & 0.0 & 26.5 & 32.7 & 38.1 & 2.3 & 0.0 & 27.3 & 33.2 & 37.2 & 19.0 & 17.1 \\
\quad J+Self & 3.3 & 55.6 & 13.2 & 1.5 & 26.5 & 3.0 & 56.5 & 13.4 & 1.6 & 25.4 & 30.5 & 28.6 \\
\quad J+Facts & 2.8 & 23.3 & 41.7 & 0.1 & 32.1 & 3.0 & 21.9 & 44.6 & 0.0 & 30.6 & 20.0 & 21.9 \\
\quad J+Self+Facts & 3.3 & 55.5 & 14.3 & 1.6 & 25.2 & 3.2 & 56.9 & 14.3 & 1.8 & 23.8 & 32.4 & 35.2 \\
\quad J+Self+Facts$\times$3 & 3.3 & 55.9 & 12.7 & 1.6 & 26.5 & 3.3 & 57.2 & 14.3 & 1.7 & 23.6 & 40.0 & 41.0 \\
MEMIT, all 891 updates in one batch & 0.9 & 0.0 & 1.4 & 0.4 & 97.3 & 1.1 & 0.0 & 1.3 & 0.3 & 97.2 & 8.6 & 11.4 \\
In-context store, all 891 facts$^\dagger$ & 5.8 & 36.0 & 8.5 & 0.1 & 49.5 & 4.2 & 12.2 & 44.0 & 0.1 & 39.5 & 68.6 & 71.4 \\
BM25 retrieval, $k$=4$^\dagger$ & 5.3 & 78.5 & 3.4 & 0.1 & 12.6 & 4.4 & 78.7 & 5.4 & 0.1 & 11.4 & 80.0 & 71.4 \\
\bottomrule
\end{tabular}%
}
\caption{What questions outside the update receive (\%): the 755 same-relation probes and the 35 held-out known facts (unedited model in the terse format of the updated models). $^\dagger$Unedited weights with update facts in the system prompt (one deterministic run); asked with the same prompt and no update facts, the unedited model answers all 35 held-out known facts correctly.}
\label{tab:composition}
\end{table*}

\begin{table}[t]
\centering\small
\resizebox{\columnwidth}{!}{%
\begin{tabular}{@{}lcc@{}}
\toprule
\emph{Leakage into same-relation probes} & typed & spoken \\
\cmidrule(l){2-3}
J+Gold $-$ J+OtherRel & $-$29.6 to $-$9.1 (6/6) & $-$33.7 to $-$13.8 (6/6) \\
T+Gold $-$ T+OtherRel & $-$27.5 to $-$5.9 (6/6) & $-$23.2 to $-$7.5 (6/6) \\
J+Self $-$ J & $-$42.3 to $-$17.8 (6/6) & $-$45.5 to $-$20.7 (6/6) \\
J+Facts $-$ J & $-$15.9 to $-$7.4 (6/6) & $-$23.1 to $-$8.3 (6/6) \\
J+Self+Facts $-$ J & $-$41.4 to $-$17.8 (6/6) & $-$44.6 to $-$22.4 (6/6) \\
\midrule
\emph{Other outcomes on the probes} & typed & spoken \\
\cmidrule(l){2-3}
Abstention: J+Self $-$ unedited & $-$3.0 to $+$2.9 (2/6) & $-$1.6 to $+$41.7 (5/6) \\
Correct: J+Gold $-$ J+OtherRel & 0.0 to $+$5.4 (2/6) & $-$0.3 to $+$3.8 (1/6) \\
Related-relation leakage: J+Self+Facts $-$ J & $-$18.2 to $-$5.8 (6/6) & $-$19.1 to $-$5.6 (6/6) \\
Neighborhood score: J $-$ unedited & $-$40.7 to $-$21.9 (5/5) &  \\
\quad J+Gold $-$ J & $+$2.6 to $+$6.2 (5/5) &  \\
\quad J+Self $-$ J & $+$2.7 to $+$5.6 (5/5) &  \\
\midrule
\emph{Known facts answered correctly} & typed & spoken \\
\cmidrule(l){2-3}
All screened: J $-$ Replay & $-$58.3 to $-$37.5 (6/6) & $-$51.9 to $-$19.5 (6/6) \\
Held out: J+Facts $-$ J & $+$5.7 to $+$17.0 (4/6) & $+$6.1 to $+$15.0 (5/6) \\
\quad J+Self+Facts $-$ J & $+$6.3 to $+$20.0 (5/6) & $+$3.4 to $+$23.8 (6/6) \\
\quad J+Self+Facts $-$ J+Self & $+$1.9 to $+$9.2 (1/6) & $-$4.0 to $+$9.4 (2/6) \\
\midrule
\emph{Spoken target questions} & held-out voices & MMS voice \\
\cmidrule(l){2-3}
Accuracy: J $-$ T & $+$27.7 to $+$79.7 (6/6) & $+$14.9 to $+$27.2 (6/6) \\
\quad T+Gold $-$ T & $-$4.2 to $-$1.2 (5/6) & $-$2.8 to $+$0.2 (2/6) \\
\quad J+Gold $-$ J & $-$8.7 to $-$0.2 (5/6) & $-$6.1 to $-$2.6 (6/6) \\
\quad J+Self $-$ J & $-$1.9 to $-$0.3 (5/6) & $-$6.4 to $-$0.5 (5/6) \\
\quad J+Self+Facts $-$ J & $-$1.7 to $-$0.1 (4/6) & $-$5.7 to 0.0 (5/6) \\
\bottomrule
\end{tabular}%
}
\caption{Changes between conditions over the models with the real-world updates, in points: lowest to highest estimate and, in parentheses, the number of models whose 95\% bootstrap interval excludes zero / the number tested. Pairs are formed within a model, by probe, known fact (52--123 screened, 33--64 of them held out) or update. Neighborhood score: typed probes.}
\label{tab:contrasts}
\end{table}

\paragraph{Added same-relation questions.} T+Gold's assignment is 3.3 points [1.9, 4.8] below T's when the added answers count among the relation's trained answers; over update objects alone it is 75.4 against 68.5\%, since fewer of them surface. Against J+OtherRel, J+Gold also narrows the related-relation leakage by 2.5--14.6 points on all six models. On Qwen2.5-Omni, it narrows the leakage on paraphrased probes by 25.6 / 28.3, at a cost of 2.7--4.7 points against J on unseen synthesizers and transcripts.

\paragraph{Relation facts.} The known-fact gain of J+Self+Facts over J has an interval above zero on every model and in both modalities, except for typed questions on Gemma-4 (Table~\ref{tab:contrasts}). Over J+Self alone, the relation facts add 4.8 points typed [1.6, 8.1] and 4.5 spoken [1.4, 7.9] on average over the six models; on single models the gain is rarely separable from zero, and on Gemma-4 they lower spoken known-fact accuracy by 4.0 points.

\paragraph{Unedited answers as targets.} On paraphrased probes, J+Self leaks into 13.1 / 13.9\%, against 52.6 / 55.8\% for J. The lower accuracy of J+Self on transcripts is abstention under uncertainty. On Whisper transcripts that contain the subject and the relation it answers 99.5\% of its targets, against 99.7\% for J, and on garbled ones it abstains on 53.2\% where J guesses.

\paragraph{Probability-based scores.} Generation favors J+Self over J+Gold on every model, whereas the score's order changes from model to model. CounterFact+'s dynamic form \cite{hoelscher-obermaier-etal-2023-detecting}, which states the update's own fact before the question, moves by at most 2.8 points under updating and the interventions. Probabilities do register scope when they are summed over all update objects of the relation (up to 20 scored per relation, scaled to their number) rather than compared with one wrong candidate. This total falls by 15--24 points under J+Self, J+Self+Facts and J+Gold on Qwen2.5-Omni (CounterFact: Appendix~\ref{app:cft}). On the real-world updates the estimate is noisy, because relations have up to several hundred objects. J+Facts leaves it unchanged although its leakage falls by 10.3 / 14.3 points.

\section{Results across Models and Other Update Sets}\label{app:models}

\begin{table*}[t]
\centering
\resizebox{\textwidth}{!}{%
\begin{tabular}{lcccccccccc}
\toprule
 & \multicolumn{3}{c}{Target accuracy} & \multicolumn{2}{c}{Mis-assigned (\% of failures)} & \multicolumn{5}{c}{Same-relation leakage} \\
\cmidrule(lr){2-4}\cmidrule(lr){5-6}\cmidrule(lr){7-11}
Model & T, spoken & S, typed & J & T, spoken & S, typed & T & J & J+Gold & J+Self & J+Self+Facts \\
\midrule
Qwen2.5-Omni & 58.5 & 77.7 & 100.0 / 98.8 & 65 & 80 & 41.1 / 42.9 & 52.0 / 58.9 & 26.5 / 27.3 & 13.2 / 13.4 & 14.3 / 14.3 \\
Qwen3-Omni & 19.9 & 35.2 & 100.0 / 94.8 & 36 & 52 & 21.1 / 20.1 & 33.2 / 39.9 & 23.9 / 28.2 & 15.3 / 19.2 & 15.3 / 17.5 \\
Kimi-Audio & 55.8 & 69.3 & 100.0 / 99.4 & 67 & 72 & 47.4 / 46.7 & 58.9 / 61.7 & 26.3 / 27.7 & 16.6 / 17.6 & 17.5 / 17.6 \\
MiniCPM-o & 36.6 & 59.3 & 100.0 / 97.0 & 47 & 62 & 34.6 / 29.1 & 43.1 / 51.3 & 22.1 / 26.5 & 15.6 / 20.0 & 15.3 / 19.7 \\
Gemma-4 & 18.6 & 30.6 & 100.0 / 98.2 & 35 & 40 & 29.0 / 25.5 & 41.2 / 55.9 & 19.9 / 28.2 & 9.5 / 15.7 & 9.7 / 15.0 \\
Voxtral & 71.5 & 73.9 & 100.0 / 99.2 & 63 & 33 & 33.9 / 39.5 & 38.8 / 51.1 & 16.2 / 19.0 & 12.5 / 14.7 & 11.7 / 14.3 \\
\bottomrule
\end{tabular}%
}
\caption{Main conditions on each of the six models that receive the real-world updates. Target accuracy (\%): text-input updates from held-out voices, speech-input updates typed, joint updates typed / held-out voices. Mis-assigned: share of the failed cross-modal answers that give another update's object of the same relation; it is the most common failure in at least one direction on every model but Gemma-4. Leakage: same-relation probes, typed / spoken.}
\label{tab:replic}
\end{table*}
\begin{table}[t]
\centering\small
\resizebox{\columnwidth}{!}{%
\begin{tabular}{@{}lcc@{}}
\toprule
\emph{Target accuracy} & Whisper transcript & MMS voice \\
\cmidrule(l){2-3}
T & 69.7 {\scriptsize [61.0, 76.2]} & 20.8 {\scriptsize [5.1, 30.4]} \\
J & 79.9 {\scriptsize [68.4, 88.8]} & 41.7 {\scriptsize [32.3, 47.6]} \\
J+Self+Facts & 72.3 {\scriptsize [64.7, 83.4]} & 38.3 {\scriptsize [28.7, 44.0]} \\
\midrule
\emph{Text- or speech-input update} & T & S \\
\cmidrule(l){2-3}
Accuracy on paraphrases, trained modality & 88.8 {\scriptsize [68.8, 94.9]} & 87.8 {\scriptsize [73.0, 96.6]} \\
Assignment, other modality, former holder known & 89.5 {\scriptsize [74.4, 98.7]} & 91.4 {\scriptsize [81.4, 98.6]} \\
\midrule
\emph{Spoken target questions} & recognized & misrecognized \\
\cmidrule(l){2-3}
T, held-out voices: mis-assigned & 12.4 {\scriptsize [4.8, 18.6]} & 39.3 {\scriptsize [29.0, 44.9]} \\
\quad assignment & 80.1 {\scriptsize [62.7, 94.9]} & 38.0 {\scriptsize [15.0, 66.0]} \\
J, MMS voice: accuracy & 81.3 {\scriptsize [63.0, 88.2]} & 30.4 {\scriptsize [22.4, 36.0]} \\
\midrule
\emph{Same-relation probes} & typed & spoken \\
\cmidrule(l){2-3}
Abstention: unedited & 18.4 {\scriptsize [2.1, 58.5]} & 9.8 {\scriptsize [0.0, 51.3]} \\
\quad J+Self & 18.2 {\scriptsize [2.0, 55.6]} & 19.9 {\scriptsize [2.3, 56.5]} \\
\quad J+Self+Facts & 20.9 {\scriptsize [4.7, 55.5]} & 24.4 {\scriptsize [6.3, 56.9]} \\
Added question's answer: J & 0.5 {\scriptsize [0.1, 1.1]} & 0.4 {\scriptsize [0.1, 0.7]} \\
\quad J+Gold & 28.8 {\scriptsize [14.2, 36.4]} & 29.8 {\scriptsize [11.8, 36.2]} \\
Correct: J+Gold & 5.4 {\scriptsize [2.7, 11.7]} & 4.1 {\scriptsize [2.2, 9.1]} \\
Update object where unedited abstains: T, S, J$^\dagger$ & 47.5 {\scriptsize [32.6, 57.5]} &  \\
Leaked objects from the probed relation: T, S, J & 90.3 {\scriptsize [79.7, 98.5]} & 92.2 {\scriptsize [87.3, 98.6]} \\
\midrule
\emph{Leakage into related-relation probes} & typed & spoken \\
\cmidrule(l){2-3}
T & 32.0 {\scriptsize [18.2, 47.4]} & 21.3 {\scriptsize [9.0, 32.6]} \\
S & 22.9 {\scriptsize [10.1, 36.0]} & 35.8 {\scriptsize [15.6, 47.9]} \\
J & 35.7 {\scriptsize [18.6, 48.4]} & 36.2 {\scriptsize [19.3, 47.8]} \\
J+Self+Facts & 21.9 {\scriptsize [12.8, 30.7]} & 22.0 {\scriptsize [13.7, 31.3]} \\
\midrule
\emph{Known facts, all screened: correct} & typed & spoken \\
\cmidrule(l){2-3}
Replay & 70.9 {\scriptsize [63.8, 85.5]} & 59.0 {\scriptsize [33.1, 77.6]} \\
T & 26.4 {\scriptsize [20.5, 40.6]} & 39.2 {\scriptsize [21.2, 55.4]} \\
S & 49.3 {\scriptsize [35.7, 68.5]} & 25.0 {\scriptsize [13.8, 41.3]} \\
J & 26.4 {\scriptsize [19.0, 39.9]} & 22.8 {\scriptsize [13.6, 33.7]} \\
\bottomrule
\end{tabular}%
}
\caption{Further outcomes over the six models with the real-world updates (\%; mean over models [lowest, highest]). Column heads change by block. Recognized: Whisper's transcript of the clip contains the subject. Leaked objects from the probed relation: 41--54\% would be expected if they were drawn uniformly from all updates. $^\dagger$The three models that abstain on at least 10\% of the typed probes before updating.}
\label{tab:ranges}
\end{table}

\paragraph{Differences between models.} Gemma-4 and Qwen3-Omni transfer least, with 47.3 and 48.9\% availability after T, and about 60\% of their failures there name neither an updated nor the old answer. The abstention that J+Self brings back on Gemma-4 comes with lower target accuracy on Whisper transcripts and reaches 16--20\% of the spoken known facts, against at most 2\% on the other models.

\paragraph{Non-person updates.} The main updates all have a person as answer. To test other answers, we train a separate batch of 469 Wikidata updates with organizations as answers on Qwen2.5-Omni. It holds 405 changes in a footballer's current club and 64 in an organization's parent organization, screened like the person-valued one: changes with a current statement starting 2025-03-01 to 2026-10-16 and an ended previous one, most-linked subjects first (35 with the previous value named by the model), national teams excluded and aliases that occur inside another object's name dropped; probes ask the relation about 435 other subjects whose current statement started before 2024. Transfer, leakage, abstention and known facts behave as on the person-valued updates. Text-input updates reach 99.6\% typed but 29.6\% spoken, speech-input updates 98.6\% spoken but 50.0\% typed, and joint updates 99.6 / 96.6\%. Text-input updates leak into 55.1\% of the typed probes, against 11.3\% before updating, and abstention falls from 21.4 to 0.0\%. Of the cross-modal failures, 93\% give another update's object, mostly in the larger of the two relations.

\section{Repair}\label{app:repair}
\paragraph{Methods.} Table~\ref{tab:repair} compares joint updating with per-checkpoint repair and with updates in context. J-repair is J with typed question and cloze-form examples and the update question spoken in four training voices, optionally with signal augmentation, one random perturbation per clip: time stretch at 0.9--1.1$\times$, pitch shift of up to $\pm$2 semitones, Gaussian noise at 15--25 dB SNR, or a telephone band. The AFFIRM-style proxy \cite{hsu2026repairingspeechaccesstext} is a simplified baseline, a low-rank affine correction of the layer-20 state on spoken prompts, fitted on the updated checkpoint to its text path with KL and a cosine term; it leaves out AFFIRM's staged training and query-conditioned correction. The ASR cascade gives Whisper's transcript to the updated model. The in-context store, served with vLLM, puts all update facts in the unedited model's prompt; BM25 retrieves the top $k$ by the question or its Whisper transcript. Both run the unedited model, whose answers to unrelated spoken questions keep their own longer format and abstentions, with 48.3\% correct without context; few switch to a stored fact.

\begin{table*}[t]
\centering\small
\setlength{\tabcolsep}{4pt}
\resizebox{\textwidth}{!}{%
\begin{tabular}{lcccccccccc}
\toprule
 & \multicolumn{2}{c}{Kokoro (held-out voices)} & ASR & \multicolumn{2}{c}{MMS (unseen)} & \multicolumn{2}{c}{Parler (unseen)} & \multicolumn{2}{c}{F5 (unseen)} & Spoken locality \\
\cmidrule(lr){2-3}\cmidrule(lr){5-6}\cmidrule(lr){7-8}\cmidrule(lr){9-10}
Method & dir & para & dir & dir & para & dir & para & dir & para & acc / switch \\
\midrule
Text-input update & 60.5 & 53.0 & 70.5 & 31.6 & 25.5 & 39.4 & 31.3 & 55.9 & 48.1 & 80.7 / 0.0 \\
\midrule
\multicolumn{11}{l}{\emph{Speech of the updates used}} \\
AFFIRM-style proxy (best tuned: r256) & 94.7 & 77.5 & 70.5 & 40.0 & 30.4 & 48.9 & 38.4 & 75.4 & 63.0 & 79.6 / 0.1 \\
J-repair (joint update) & 99.3 & 90.9 & 82.1 & 45.7 & 39.8 & 55.8 & 47.5 & 85.7 & 76.9 & 84.1 / 0.2 \\
\quad + signal augmentation & \textbf{99.7} & \textbf{94.8} & \textbf{84.8} & \textbf{53.2} & \textbf{46.9} & \textbf{61.4} & \textbf{53.8} & \textbf{90.3} & \textbf{83.1} & 82.8 / 0.3 \\
\midrule
\multicolumn{11}{l}{\emph{No new audio per update}} \\
In-context store (all 891 facts) & 72.3 & 70.6 & 79.1 & 44.2 & 40.5 & 49.0 & 46.1 & 71.2 & 67.8 & 40.7 / 0.0$^\dagger$ \\
Retrieval, BM25 on transcript ($k$=1 / 4) & 71.5 / 76.5 & 68.3 / 74.5 & 71.2 / 74.9 & 40.7 / 44.2 & 39.3 / 43.1 & 52.2 / 55.2 & 48.5 / 51.1 & 67.6 / 72.7 & 64.2 / 69.4 & 39.3 / 38.3 (2.5 / 0.5) \\
\bottomrule
\end{tabular}%
}
\caption{Repairs (question and cloze-form examples, Table~\ref{tab:notation}, so the text-input update reaches 60.5\% from held-out voices against T's 58.5\% in Table~\ref{tab:select}). New-answer \% on direct (dir) and paraphrased (para) questions. Spoken locality: accuracy on 600 unrelated spoken questions ($^\dagger$300 of them) / share answered with an update object instead; for retrieval, accuracy at $k$=1 / 4 with switches in parentheses. Weight-based rows: mean of 3 seeds; in-context store and retrieval: one run each.}
\label{tab:repair}
\end{table*}

\paragraph{Results.} At the same speech supervision, joint updating with signal augmentation is the strongest of these repairs with every synthesizer. J-repair already exceeds the AFFIRM-style proxy after tuning its layer, rank and epochs by 4.7 points [3.7, 5.6] on direct and 13.4 [12.0, 14.7] on paraphrased questions (held-out voices, paired by update). The cascade and transcript retrieval are bounded by recognizing rare names; retrieval reaches 98\% on clips whose transcript contains the subject. On questions outside the updates, the in-context store leaks mainly into spoken questions, and retrieval abstains more often than the unedited model (last rows of Table~\ref{tab:composition}).

\section{CounterFact Edits}\label{app:cft}

\paragraph{Design.} We sample 6{,}000 CounterFact edits \cite{meng2022locating}, keep the 1{,}850 whose true object Qwen2.5-Omni gives typed and from all four evaluation voices and whose new object it does not give typed, and draw 500 (33 relations, 1--52 edits each). Each relation receives a question template and two held-out paraphrases; training follows the counterfactual setup (Appendices~\ref{app:impl} and~\ref{app:data}; 3 seeds). J+Gold adds one same-relation question per edit about the subject of a CounterFact record outside the edits and their evaluated neighbors, with that record's true object as answer and no edit's old or new object among the answers. This gives 466 questions, since sport and part of continent have no such answer. J+Self gives 353 of them the unedited model's answer to the typed question as target, since the others are empty or name an edit's object, and J+Gold (matched) gives the same 353 questions their true objects. CounterFact's neighborhood prompts are cloze prefixes; we ask each prompt's subject with the relation's question template, typed and from held-out voices (2{,}554 neighbors), so the numbers are not directly comparable with published CounterFact scores. The true object of 1{,}878 neighbors is also the new object of another edit; an answer naming it counts as correct, not as leakage.

\paragraph{Results.} Cross-modal failures on these known facts mostly return the true object (Table~\ref{tab:cft}), while the neighbors receive update objects in large numbers, more so in relations with more edits. After text-input updating, typed leakage is 52.8\% for 1--5 edits and 84.8\% for 21 or more. Against replay alone, leakage reaches the untrained modality at a factor of 0.49 for text-input and 0.36 for speech-input updates, alike on known and other neighbors, and joint updates carry it into both. Unlike the neighborhood score (Figure~\ref{fig:outcomes}b), the total probability of the relation's update objects ranks the interventions as generation does. J+Self $-$ J+Gold is $-$2.6 [$-$3.8, $-$1.2] typed and $-$1.2 [$-$2.5, 0.0] spoken, and J+Self $-$ J+Gold (matched) $-$5.1 [$-$6.3, $-$3.8] and $-$4.2 [$-$5.4, $-$3.1]. On the 676 neighbors whose true object is no edit's new object, the score's reversal is larger. From J+Gold (matched) to J+Self, correct answers change by $+$9.2 / $+$7.9, leakage by $-$8.8 / $-$7.0 and the neighborhood score by $-$8.7 / $-$10.7 points, and all intervals exclude zero.

\begin{table*}[t]
\centering\small
\resizebox{\ifdim\width>\linewidth\linewidth\else\width\fi}{!}{%
\begin{tabular}{llcccccc}
\toprule
 & & Target & \multicolumn{3}{c}{Neighbors, generated} & \multicolumn{2}{c}{Neighborhood score} \\
\cmidrule(lr){4-6}\cmidrule(lr){7-8}
Condition & query & new / true & correct & leakage & known facts & pass & pass, leakage \\
\midrule
Unedited & typed & -- & 64.6 & 13.1 & 100.0 & 88.5 & 9.2 \\
 & spoken & -- & 54.2 & 15.8 & 100.0 & 81.8 & 11.8 \\
Replay & typed & -- & 61.9 & 14.9 & 87.4 & 88.3 & 10.3 \\
 & spoken & -- & 50.3 & 21.7 & 82.1 & 81.7 & 14.8 \\
T: text & typed & 100.0 / 0.0 & 16.6 & 72.8 & 17.2 & 39.3 & 46.1 \\
 & spoken & 43.0 / 38.0 & 32.4 & 50.0 & 48.3 & 57.6 & 31.0 \\
S: speech & typed & 23.5 / 61.0 & 49.9 & 34.2 & 67.4 & 72.6 & 19.4 \\
 & spoken & 99.6 / 0.1 & 13.5 & 75.7 & 16.3 & 36.8 & 52.5 \\
J: text + speech & typed & 100.0 / 0.0 & 15.8 & 76.1 & 16.6 & 36.8 & 47.1 \\
 & spoken & 99.0 / 0.3 & 12.8 & 78.0 & 14.5 & 35.0 & 53.6 \\
\quad J+Gold & typed & 100.0 / 0.0 & 23.2 & 51.1 & 28.2 & 50.1 & 28.4 \\
 & spoken & 98.6 / 0.1 & 17.1 & 52.1 & 24.2 & 45.7 & 31.7 \\
\quad J+Self & typed & 100.0 / 0.0 & 29.6 & 49.0 & 37.0 & 43.9 & 26.5 \\
 & spoken & 98.4 / 0.5 & 23.2 & 50.8 & 33.0 & 39.3 & 30.5 \\
\quad J+Gold (matched) & typed & 100.0 / 0.0 & 23.9 & 55.0 & 29.2 & 48.8 & 30.4 \\
 & spoken & 98.5 / 0.4 & 18.0 & 55.7 & 25.2 & 45.3 & 35.1 \\
\midrule
\multicolumn{8}{l}{\emph{Paired differences (points) [95\% interval]}} \\
J+Gold $-$ J & typed & -- & $+$7.4 [$+$5.6, $+$9.3] & $-$25.0 [$-$27.5, $-$22.4] & -- & $+$13.3 [$+$10.9, $+$15.6] & -- \\
 & spoken & -- & $+$4.3 [$+$2.8, $+$6.0] & $-$25.9 [$-$28.2, $-$23.6] & -- & $+$10.7 [$+$8.4, $+$12.8] & -- \\
J+Self $-$ J & typed & -- & $+$13.8 [$+$11.8, $+$16.1] & $-$27.1 [$-$29.8, $-$24.5] & -- & $+$7.0 [$+$5.1, $+$9.0] & -- \\
 & spoken & -- & $+$10.4 [$+$8.4, $+$12.4] & $-$27.3 [$-$29.8, $-$24.9] & -- & $+$4.3 [$+$2.6, $+$6.1] & -- \\
J+Self $-$ J+Gold & typed & -- & $+$6.4 [$+$4.8, $+$8.0] & $-$2.1 [$-$4.0, $-$0.2] & -- & $-$6.2 [$-$8.5, $-$3.9] & -- \\
 & spoken & -- & $+$6.1 [$+$4.6, $+$7.4] & $-$1.4 [$-$3.3, $+$0.4] & -- & $-$6.4 [$-$8.8, $-$4.2] & -- \\
J+Self $-$ J+Gold (matched) & typed & -- & $+$5.7 [$+$4.1, $+$7.4] & $-$6.0 [$-$7.7, $-$4.3] & -- & $-$4.9 [$-$7.2, $-$2.9] & -- \\
 & spoken & -- & $+$5.2 [$+$3.8, $+$6.7] & $-$4.9 [$-$6.7, $-$3.3] & -- & $-$6.0 [$-$8.2, $-$4.0] & -- \\
\bottomrule
\end{tabular}%
}
\caption{CounterFact edits (500; \%). Target: new / true object. Neighbors (2{,}554): correct answers, leakage (the probe's own edit's new object or another edit's) and known facts (\% correct on the 1{,}301 neighbors the unedited model answers correctly typed and spoken). Neighborhood score: share of neighbors whose true object outscores the edit's new object, and the leakage among those. Lower block: differences paired by probe and seed, intervals over edits.}
\label{tab:cft}
\end{table*}

\end{document}